\documentclass{article}
\PassOptionsToPackage{table}{xcolor}
\usepackage{amsmath,amssymb}
\usepackage{style}
\usepackage{natbib,booktabs,fontawesome5}
\usepackage{xspace,adjustbox,threeparttable,placeins}
\usepackage[colorlinks,allcolors=accent]{hyperref}
\usepackage[capitalize,nameinlink]{cleveref}

\newcommand{\E}{\mathbb{E}}
\newcommand{\ours}{BanDiT\xspace}
\newenvironment{finding}{\begin{bluebox}{Finding:}}{\end{bluebox}}
\definecolor{oursrow}{HTML}{FDEDE7}
\newcolumntype{F}{>{\columncolor{white}[0pt][\tabcolsep]}l}
\newcolumntype{E}{>{\columncolor{white}[\tabcolsep][0pt]}c}

\newcommand{\banditsubtitle}{Pruning Frozen Diffusion Transformers Once for Any Budget}
\newcommand{\affmark}[1]{\texorpdfstring{\textsuperscript{#1}}{}}
\newcommand{\banditfirstrow}{Walter~Simoncini\affmark{1}, Dheeraj~Varghese\affmark{1,*},
  Pedro~M.~P.~Curvo\affmark{1,*}}
\newcommand{\banditsecondrow}{Gertjan~J.~Burghouts\affmark{2}, Cees~G.M.~Snoek\affmark{1}}
\newcommand{\banditbyline}{\banditfirstrow, \banditsecondrow}
\newcommand{\banditaffiliations}{\affmark{1}University of Amsterdam\quad
  \affmark{2}TNO, Intelligent Imaging}
\newcommand{\equalcontribution}{\textsuperscript{*}Equal contribution.}
\newcommand{\correspondence}{w.simoncini@uva.nl}
\hypersetup{pdftitle={BanDiT: \banditsubtitle},pdfauthor={\banditbyline}}

\begin{document}
\begin{wtctitleblock}
  \wtctitle{BanDiT}{\banditsubtitle}
  \begin{center}
    {\sffamily\bfseries\banditfirstrow\\[2pt]\banditsecondrow\par}
    \smallskip
    {\sffamily\banditaffiliations\par}
  \end{center}
  \begin{abstract}
Diffusion Transformers (DiTs) incur high inference costs by evaluating a large network at every sampling step.
Pruning reduces this cost, but existing methods either correct the pretrained weights separately for each target sparsity, or train the network itself to support several sparsities. We propose \ours (Budget-adaptive nested DiT), which makes a pretrained DiT elastic while keeping its weights frozen. \ours ranks the components of the network by their effect on the generated sample, the endpoint of the sampling trajectory, and obtains any sparsity by removing the lowest-ranked units first.
Every sparsity is thus served by the same weights, and can change from one sampling step to the next.
To recover the quality lost to pruning, we train a small adapter with $0.9\%$ of the parameters, conditioned on the current sparsity.
On ImageNet $256{\times}256$, a single frozen DiT-XL/2 with $40\%$ of its compute removed reaches near-dense quality and outperforms pruning methods that correct the weights separately for each sparsity.%
\end{abstract}

  \wtctitlefooter{%
    \equalcontribution\par
    \textbf{Correspondence:} \href{mailto:\correspondence}{\correspondence}\par\medskip
    \href{http://bandit.ashita.nl/}{\faGlobe~\textbf{Website}}\qquad
    \href{https://github.com/WalterSimoncini/bandit}{\faGithub~\textbf{GitHub}}%
  }
\end{wtctitleblock}
\begin{figure}[!ht]
  \centering
  \includegraphics[width=\textwidth]{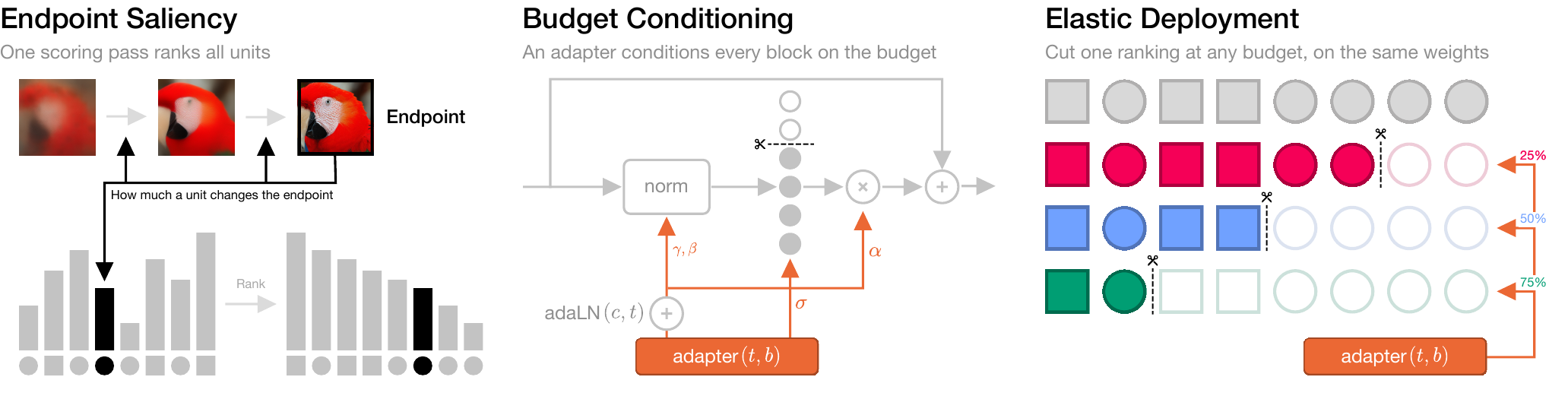}
  \captionsetup{font=normalsize,skip=2pt}
  \caption{\textbf{\ours makes a frozen DiT elastic.}
    \textit{Endpoint saliency} (\cref{sec:method:scores,sec:method:order}): we score every MLP neuron and attention head by how much its removal changes the generated sample, i.e., the endpoint of the sampling trajectory, and sort all units into a single ranking.
    \textit{Budget conditioning} (\cref{sec:method:adapter}): a small adapter conditions the frozen model on the time step $t$ and the budget $b$, offsetting the adaLN scales and shifts $\gamma, \beta$ and gates $\alpha$, and rescaling the surviving units by $\sigma$.
    \textit{Elastic deployment} (\cref{sec:method:deploy}): every budget removes the lowest-ranked units of the same frozen weights, so the model can switch budgets at every step.
    Circles denote neurons and squares heads.}
  \label{fig:overview}
\end{figure}

\clearpage
\section{Introduction}
\label{sec:intro}

Diffusion Transformers (DiTs)~\citep{Peebles_2023_ICCV} have become the de facto architecture for generative modeling, achieving strong results across image, video, and scientific domains~\citep{esser2024sd3,polyak2024moviegen,nvidia2025cosmos}.
Their sampling, however, evaluates a large network at every step, which makes generation expensive.
The compute available at inference, however, is rarely fixed, as it varies with the hardware, the request load and the latency constraints.
Ideally, a deployed model should therefore be able to trade generation quality for compute at inference, so that it can meet any budget.
Structured pruning offers such a trade-off: the more neurons and attention heads it removes, the cheaper every sampling step becomes, which also makes it complementary to taking fewer steps~\citep{salimans2022progressive, song2023consistency} or reusing computation across steps~\citep{learning-to-cache, teacache}.
For DiTs, MosaicDiff~\citep{Guo_2025_ICCV} and Diff-ES~\citep{diff-es} further adapt pruning to the sampling trajectory, assigning each stage its own sparsity and correcting the remaining weights to compensate for the removed units.
However, pruning targets a single sparsity, meaning that every additional budget requires a new search, calibration and set of weights.

Elastic models, in contrast, serve many compute budgets from a single set of weights.
Slimmable networks~\citep{yu2018slimmable, yu2019universally} introduced this idea for CNNs, training a model to run at several widths.
Later work extended it to transformers, training their sub-networks~\citep{devvrit2024matformer, flextron} or extracting them from a pretrained model without retraining~\citep{snapvit, secretly-elastic}.
In diffusion models, however, elastic methods either train a new model or fine-tune a pretrained one, and often only support the budgets fixed during training. Looped DiTs~\citep{lift, chng2026looped, goyal2026elt} and elastic supernetworks~\citep{hu2026snapgen, du2026elasticdit} are trained from scratch, while DyDiT~\citep{zhao2024dydit}, OFA-Diffusion~\citep{ofa-diffusion} and E-DiT~\citep{wang2026elastic} fine-tune a pretrained model. DyDiT and E-DiT adapt their compute to each sample and timestep, but only around the average budget they were fine-tuned for.
Whether a pretrained DiT can be made elastic while its weights stay frozen, so that it serves any budget chosen at inference, thus remains an open question.

In this work, we show that it can, by deriving all budgets from a single ranking of the network's units.
Once the units are ranked, any budget can be met by removing the least important ones first.
The resulting sub-networks are nested and share the same frozen weights, so that the model can switch between them at every sampling step.
Their quality thus depends on which units the ranking removes first.
Pruning criteria usually rank a unit by its effect on a single network evaluation, yet in a DiT every sampling step feeds the next, so that a unit that barely changes one prediction can still shift the generated sample.
In \ours (Budget-adaptive nested DiT, \cref{fig:overview}), we therefore rank each MLP neuron and attention head by its effect on the generated sample itself, and estimate this \emph{endpoint saliency} through the full sampling trajectory.
Nevertheless, the units that are kept are still calibrated for the dense network.
MosaicDiff and Diff-ES address this without training, by correcting the remaining weights on calibration data, but must store a separate set of weights for every budget.
We instead keep the weights frozen and train a small budget-conditioned adapter with $0.9\%$ additional parameters, which recovers the quality lost to pruning at any budget.
On ImageNet at $256{\times}256$, a single frozen DiT-XL/2 with $40\%$ of its compute removed, mostly in the noisiest steps, reaches an FID of 2.32, close to the dense model's 2.28 and below Diff-ES (2.93) and MosaicDiff (3.24).
The gap to both methods also widens as fewer sampling steps are used.

\begin{bluebox}{Contributions}
\begin{list}{\arabic{enumi}.}{%
  \usecounter{enumi}%
  \setlength{\leftmargin}{1.5em}%
  \setlength{\labelwidth}{1em}%
  \setlength{\labelsep}{.5em}%
  \setlength{\topsep}{3pt}%
  \setlength{\partopsep}{0pt}%
  \setlength{\itemsep}{3pt}%
  \setlength{\parsep}{0pt}%
}

  \item \textbf{Endpoint saliency.}
  We derive a saliency for every MLP neuron and attention head from a second-order expansion of the change of the generated latent, and estimate it through the full guided sampling trajectory with random probes (\cref{sec:method:scores}).

  \item \textbf{One ranking for every budget.}
  A greedy pass that keeps the interactions within each output projection turns one scoring pass on the dense model into a single ranking that serves any constant or per-stage budget (\cref{sec:method:order}).

  \item \textbf{Budget conditioning.}
  A budget-conditioned adapter, which offsets the adaLN modulation and rescales the kept units, recovers the quality lost to pruning with $0.9\%$ of the parameters, while the pretrained weights stay unchanged (\cref{sec:method:adapter}).

\end{list}
\end{bluebox}

\section{Related Work}
\label{sec:related-works}

\noindent\textbf{Structured pruning.}
Pruning removes weights or units from a trained network while preserving its predictions~\citep{lecun1989optimal, hassibi1992second}.
Unstructured pruning removes individual weights~\citep{han2015learning} and semi-structured pruning removes regular patterns within weight matrices~\citep{frantar2023sparsegpt}, but both require dedicated kernels or hardware to run faster.
Structured pruning instead removes entire units~\citep{li2017pruning, molchanov2019importance, ouderaa2024the, berisha2025variance}, yielding a smaller network that runs faster on any hardware.
What to remove is decided by a saliency criterion, based for instance on the magnitude of the weights~\citep{han2015learning}, on this magnitude combined with the input activations~\citep{sun2024simple}, or on a second-order estimate of the increase in the loss~\citep{lecun1989optimal, hassibi1992second}.
We prune whole neurons and heads, and build our saliency on the second-order view.

\noindent\textbf{Pruning along the sampling trajectory.}
In a diffusion model, a change to the network propagates through all later sampling steps, so a criterion computed on a single evaluation ignores how a removal shifts the generated sample.
EcoDiff~\citep{zhang2026learnable} accounts for this by learning a pruning mask with an endpoint-aware loss, while MosaicDiff~\citep{Guo_2025_ICCV} and Diff-ES~\citep{diff-es} prune each stage of the trajectory separately and correct the remaining weights on calibration data.
We share both ideas, but differ in two ways.
First, these methods prune for a single sparsity, whereas we rank all units once and meet any budget by removing the lowest-ranked ones.
Second, MosaicDiff and Diff-ES correct the weights of every stage and sparsity on calibration data, whereas we keep them frozen and train a single small budget-conditioned adapter.

\noindent\textbf{Elastic networks.}
A model is elastic when it can trade computational cost for prediction quality at inference, without a separate model for each budget.
Slimmable networks~\citep{yu2018slimmable, yu2019universally} introduced this idea for CNNs, training a model to run at several widths.
Later work extended it to transformers, nesting the width of their MLPs~\citep{devvrit2024matformer}, their attention heads~\citep{flextron, haberer2024hydravit, snapvit, secretly-elastic} or their embedding dimension~\citep{valipour2023sortednet, zhang2024slicing}.
These sub-networks are trained jointly from scratch~\citep{devvrit2024matformer}, fine-tuned from a dense checkpoint~\citep{flextron, valipour2023sortednet}, or extracted from frozen pretrained weights by search~\citep{snapvit} or by optimizing a ranking~\citep{secretly-elastic}.
Similarly to the last two methods, we extract nested sub-networks from frozen pretrained weights, but rank units by their effect on the generated sample, measured through the full sampling trajectory.

\noindent\textbf{Elastic diffusion models.}
Diffusion models add a second axis, since the network is evaluated many times along the sampling trajectory. Caching exploits this axis by reusing computation across sampling steps~\citep{learning-to-cache, teacache}, independently of how the network itself is compressed.
Looped DiTs instead vary their depth by repeating a shared core~\citep{lift, chng2026looped, goyal2026elt}, while SnapGen++~\citep{hu2026snapgen} and ElasticDiT~\citep{du2026elasticdit} train supernetworks with a few nested configurations.
OFA-Diffusion extracts sub-networks through joint fine-tuning~\citep{ofa-diffusion}, while DyDiT~\citep{zhao2024dydit} and E-DiT~\citep{wang2026elastic} fine-tune the network together with routers that skip blocks, heads, channels or tokens for each sample and timestep.
Other methods act only on the tokens, and are thus complementary to removing units: DC-DiT drops the least important tokens after a learned chunking~\citep{haridas2026dcdit}, and ELIT varies the number of latent tokens that its blocks process~\citep{hajiali2026elit}.
These networks, however, are all trained or fine-tuned, and most serve only a discrete set of budgets fixed at training, whereas we keep the pretrained DiT frozen and serve any budget, which can change from one sampling step to the next.

\section{Background}
\label{sec:background}

\textbf{Diffusion Transformers.} A Diffusion Transformer (DiT)~\citep{Peebles_2023_ICCV} splits its input, an image or the latent of an autoencoder, into $N$ patch tokens and processes them through $L$ transformer blocks of width $E$, each with $A$ attention heads of dimension $d_h$ and an MLP with $H$ neurons.
Every block is conditioned on the time $t$ and the class label $y$ through adaptive LayerNorm (adaLN)~\citep{film-conditioning, Peebles_2023_ICCV}. From the sum $c = e_t(t) + e_y(y)$ of the time and class embeddings, block $l$ computes
\begin{equation}
  \mathrm{adaLN}_l(c) = W_l \operatorname{SiLU}(c) + \beta_l \in \mathbb{R}^{6E},
  \label{eq:bg-adaln}
\end{equation}
that is, a shift, a scale and a residual gate for each of its attention and MLP sub-blocks. The final LayerNorm is equally conditioned.
Although DiTs were originally designed for diffusion, the same architecture now also underlies flow-matching models~\citep{ma2024sit, esser2024sd3}.

\noindent\textbf{Sampling with Diffusion and Flow Matching.}
Diffusion models and flow matching both learn to reverse a path $x_t = \alpha_t x_0 + \sigma_t \epsilon$ that gradually turns data $x_0$ into Gaussian noise $\epsilon$~\citep{ho2020denoising, song2021score, lipman2023, liu2023rectified, albergo2023interpolants}.
The former trains the network $f_\theta(x_t, t, y)$ to predict the noise and the latter to predict the velocity of the path, but both targets are affine functions of the score $\nabla \log p_t(x_t)$~\citep{kingma2023understanding, ma2024sit}, so a model trained either way defines the probability-flow ODE of the path~\citep{song2021score}.
A deterministic sampler integrates this ODE from $x_K \sim \mathcal{N}(0, I)$ in $K$ steps.
At step $k$, classifier-free guidance (CFG)~\citep{cfg} at scale $w$ combines the class-conditional prediction with the prediction for the null label $\varnothing$,
\begin{equation}
  \tilde f_k = f_\theta(x_k, t_k, \varnothing) + w\big(f_\theta(x_k, t_k, y) - f_\theta(x_k, t_k, \varnothing)\big),
\end{equation}
and an update $F_k$, such as an Euler step for a velocity or a DDIM step~\citep{ddim} for a noise prediction, moves the state to the next time step.
The generated sample is thus the composition
\begin{equation}
  x_0 = \Phi(x_K, y) = F_1 \circ \dots \circ F_K(x_K) \in \mathbb{R}^d,
  \label{eq:bg-sampler}
\end{equation}
so each network evaluation affects the sample only through the steps that follow it.

\noindent\textbf{Structured Pruning.} Structured pruning removes entire network units, which in a transformer block are typically the MLP neurons and the attention heads~\citep{molchanov2019importance, ouderaa2024the}.
Pruning decisions can be expressed as a binary mask $g \in \{0, 1\}^{L(H+A)}$ over all neurons and heads, where $g_u {=} 1$ keeps unit $u$ and $g_u {=} 0$ removes it.
The cost of such a mask is the fraction of kept prunable compute
\begin{equation}
  C(g) = \frac{\sum_u c_u\, g_u}{\sum_u c_u},
  \label{eq:cost}
\end{equation}
where $c_u$ is the cost of unit $u$ in FLOPs, and a mask is said to meet a budget $b$, expressed as the fraction of prunable compute removed, when $C(g) \leq 1 - b$.
Since a sampler evaluates the network at every step, the budget can also vary along the trajectory~\citep{Guo_2025_ICCV, diff-es}: a stage-wise schedule assigns to each stage $s$ of $K_s$ consecutive steps a budget $b_s$ and a mask $g_s$, so that the cost of the trajectory is the step-weighted average $\sum_s K_s\, C(g_s) / K$.

\section{\ours}
\label{sec:method}

We aim to make a pretrained DiT elastic, i.e., able to serve any budget chosen at inference, while keeping its weights frozen.
To this end, we first introduce a criterion to rank each unit by the impact its removal has on the generated sample (\cref{sec:method:scores}).
We then turn these scores into a single ranking that defines nested sub-networks, one for every budget (\cref{sec:method:order}). We describe the adapter that recovers the quality lost to pruning (\cref{sec:method:adapter}). And, finally, how the three components work together at inference (\cref{sec:method:deploy}).

\subsection{Endpoint Saliency}
\label{sec:method:scores}

To meet a budget, we prune the units that change the generated sample the least when removed. One common way to score units is measuring the change in the loss due to their removal~\citep{lecun1989optimal, hassibi1992second, molchanov2019importance, ouderaa2024the} for a single network evaluation. In a sampler, however, each evaluation reaches the sample only through the steps that follow it as in \cref{eq:bg-sampler}. Hence, a unit that barely changes one prediction can still shift the sample, and since it is removed at every step, these changes accumulate along the trajectory.
We therefore score each unit by its effect on the sampling endpoint, i.e., the generated sample itself. We call this score \emph{endpoint saliency}.
Formally, the mask for a budget $b$ should solve
\begin{equation}
  \min_{\substack{g \in \{0,1\}^{L(H+A)}\\ C(g) \leq 1-b}}
  \E_{x_K,y}\left[
    \|\Phi_g(x_K,y) - \Phi_{\mathbf{1}}(x_K,y)\|_2^2
  \right],
  \label{eq:pruning}
\end{equation}
where $\Phi_g$ denotes the sampler of \cref{eq:bg-sampler} under mask $g$ and $\Phi_{\mathbf{1}}$ the dense model.
Since the mask is binary over all $L(H+A)$ units and every evaluation of the objective requires a full guided rollout, we approximate the objective around the dense model. To do so, we treat each entry $g_u$ as a gate that multiplies the output of unit $u$, let it take real values, and write $g = \mathbf{1} + \delta$, so that deleting a set of units $\mathcal{V}$ corresponds to $\delta = -\mathbf{1}_{\mathcal{V}}$.
The change of the endpoint, $r(g) = \Phi_g(x_K, y) - \Phi_{\mathbf{1}}(x_K, y)$, vanishes at the dense model, so to first order $r(\mathbf{1} + \delta) = J\delta$, where
\begin{equation}
  J = \frac{\partial \Phi_g(x_K, y)}{\partial g}\Big|_{g = \mathbf{1}} \in \mathbb{R}^{d \times L(H+A)}
\end{equation}
is the Jacobian of the full sampler with respect to the gates, and its column $J_u$ is the sensitivity of the generated latent to unit $u$.
The squared distortion then becomes
\begin{equation}
  \tfrac{1}{2}\|r(\mathbf{1} + \delta)\|^2 = \tfrac{1}{2}\,\delta^\top J^\top J\, \delta + O(\|\delta\|^3),
\end{equation}
where $J^\top J$ is the exact Hessian at $g {=} \mathbf{1}$, because the term involving second derivatives of $\Phi_g$ is multiplied by the residual, which vanishes there. Averaged over noises and labels, this distortion is dominated by the few samples with the largest sensitivity $\|J\|_F^2$.
We therefore weight each sample by $\lambda {=} 1 / \|J\|_F^2$ and define the weighted distortion $\mathcal{R}(g) = \tfrac{1}{2}\E_{x_K, y}\big[\lambda\, \|r(g)\|^2\big]$, which expands around the dense model as
\begin{equation}
  \begin{aligned}
    \mathcal{R}(\mathbf{1} + \delta) &= \tfrac{1}{2}\,\delta^\top G\, \delta + O(\|\delta\|^3), \\
    G &= \E_{x_K, y}\big[\lambda\, J^\top J\big].
  \end{aligned}
  \label{eq:gn}
\end{equation}
Deleting a single unit, $\delta = -e_u$, thus increases $\mathcal{R}$ by $\tfrac{1}{2}G_{uu}$, which defines the saliency of the unit.

\begin{bluebox}{Endpoint saliency.}
The saliency of unit $u$ is the expected share of the endpoint's squared sensitivity that falls on its gate,
\begin{equation}
  S_u = G_{uu} = \E_{x_K, y}\bigg[\frac{\| J_u \|^2}{\sum_v \| J_v \|^2}\bigg].
  \label{eq:score}
\end{equation}
\end{bluebox}

Computing every $\|J_u\|$ exactly would require one backward pass through the sampler per entry of the latent.
Instead, we use Hutchinson's estimator~\citep{hutchinson1989stochastic}: for a Rademacher probe $z$, with independent $\pm 1$ entries, the scalar $q_u {=} z^\top J_u$ satisfies $\E_z[q_u^2] = \|J_u\|^2$, and a single backward pass of $z^\top \Phi_g$ returns $q_u$ for all units at once.
We average these squares over $N_x$ noises and labels with $N_z$ probes each. We now have a saliency for every unit, estimated via $N_x N_z$ backward passes through the sampler. Yet, $S_u$ scores each unit as if it were removed alone. The next section discusses how we model cross-unit interactions.

\subsection{One Ranking for Every Budget}
\label{sec:method:order}

Sorting units by saliency already yields a ranking, but it ignores that the removed units interact in their effect on the generated sample. By \cref{eq:gn}, deleting a set $\mathcal{V}$ increases $\mathcal{R}$ by approximately
\begin{equation}
  \tfrac{1}{2}\,\mathbf{1}_{\mathcal{V}}^\top G\, \mathbf{1}_{\mathcal{V}}
  = \tfrac{1}{2} \sum_{v \in \mathcal{V}} S_v + \tfrac{1}{2} \sum_{\substack{u, v \in \mathcal{V}\\ u \neq v}} G_{uv},
\end{equation}
so the distortion of a set is the sum of its saliencies plus the cross terms $G_{uv}$ between its units.
Units that shift the sample in the same direction have positive cross terms, meaning that low-saliency units can still cause strong distortions when removed together. Hence, we model the cross terms within each sub-block, i.e., among the neurons or among the heads of one block, which are combined by the same output projection. Setting all other cross terms to zero makes $G$ block-diagonal, with one block per sub-block.
Since $\E_z[q_u q_v] = J_u^\top J_v$, the same probes estimate these terms without further backward passes. Under this block-diagonal cost, removing a unit $u$ after a set $\mathcal{V}$ increases $\mathcal{R}$ by $\tfrac{1}{2}\Delta_u$, with $\Delta_u = S_u + 2\sum_{v \in \mathcal{V} \cap \mathcal{B}(u)} G_{uv}$, where $\mathcal{B}(u)$ is the sub-block of $u$.
Starting from the dense model, we repeatedly remove the unit with the smallest score $\Delta_u / c_u$, i.e., the smallest predicted increase in distortion per FLOP saved, while keeping at least one neuron and one head per block, until the mask meets a deepest budget $b_{\max}$.
Each removal raises the scores of units in the same sub-block that shift the sample in the same direction, and lowers those that shift it in the opposite one. Units in other sub-blocks are unaffected, so we only recompute the scores of that sub-block.
The order in which units are removed defines the ranking $\pi$.

\begin{bluebox}{Nested masks.}
For any budget $b \leq b_{\max}$, the mask $M(b)$ removes the shortest prefix of $\pi$ that meets the budget,
\begin{equation}
  \begin{aligned}
    M(b) &= \mathbf{1} - \mathbf{1}_{\pi_{1:m(b)}}, \\
    m(b) &= \min\big\{m : C\big(\mathbf{1} - \mathbf{1}_{\pi_{1:m}}\big) \leq 1 - b\big\},
  \end{aligned}
  \label{eq:masks}
\end{equation}
with $\pi_{1:m} = \{\pi_1, \dots, \pi_m\}$.
\end{bluebox}

We thus obtain a ranking of functional units from a single scoring pass on the dense model. However, pruning along such a ranking still leads to a quality degradation, as surviving units are calibrated for the dense model. We recover quality via our budget-conditioned adapter, presented next.

\subsection{Budget Conditioning}
\label{sec:method:adapter}

As pruning removes units, it also shifts the residual stream, meaning that subsequent blocks observe activations they were not originally trained on, and errors further accumulate across steps. MosaicDiff~\citep{Guo_2025_ICCV} and Diff-ES~\citep{diff-es} tackle this by correcting the surviving weights on calibration data, but this requires storing separate weights for every budget and stage. We instead seek a correction that leaves weights unchanged and depends on both the budget, as, e.g., removing $10\%$ of the network requires a smaller correction than removing $50\%$, and the time step, as different steps may observe smaller or larger shifts.
DiT conditions model forwards on the time step and class via adaLN, as in \cref{eq:bg-adaln}, via per-channel shifts, scales and gates, applied independently to every block. As these vectors modulate the channels that surviving units read from and write to, we condition them on the budget as well, predicting an offset for each shift, scale and gate from the time step and budget. The adaLN modulation, however, acts on channels shared by all units, and cannot reweight individual neurons or heads. The adapter therefore also rescales each surviving unit. In practice, we first encode the timestep $t$ and the budget $b \in [0,1]$ into a shared code
\begin{equation}
  h = \mathrm{MLP}\big([\phi(t), \phi(10\,b)]\big),
  \label{eq:code}
\end{equation}
where $\phi$ is DiT's sinusoidal embedding and the factor 10 separates the embeddings of nearby budgets.
From this code, each block $l$ receives a low-rank offset to its adaLN output and a scale $\sigma_l$ that multiplies the output of each of its neurons and heads,
\begin{equation}
  \begin{aligned}
    \mathrm{adaLN}_l(c, t, b)
      &= W_l \operatorname{SiLU}(c) + \beta_l + U_l P_l\,h, \\
    \sigma_l &= \mathbf{1} + U'_l P'_l\,h,
  \end{aligned}
  \label{eq:film}
\end{equation}
where $U_l \in \mathbb{R}^{6E \times r}$, $U'_l \in \mathbb{R}^{(H+A) \times r}$ and $P_l, P'_l \in \mathbb{R}^{r \times \dim h}$ for a rank $r$.
All $U$ matrices are initialized to zero, so the untrained adapter reproduces the pretrained DiT. We train the adapter by distillation from the frozen dense model.
For each training input $(x_t, t, y) \sim \mathcal{D}$, we sample a budget $b \sim p(b)$, mask the network with $M(b)$ and condition its adapter on $b$, so that a single adapter learns the correction for every budget in the support of $p(b)$. The masked, conditioned network is the student $f_\theta^{\,b}$, and the dense model $f_\theta$ is the teacher.
The student then matches the teacher on both the class-conditional and the unconditional prediction, $y' \in \{y, \varnothing\}$, so that the guided prediction matches at every guidance scale.

\begin{bluebox}{Budget-conditioned distillation.}
\begin{equation}
  \mathcal{L} = \E_{\mathcal{D},\, b,\, y'}\, \tfrac{1}{d}
    \big\| f_\theta^{\,b}(x_t, t, y') - f_\theta(x_t, t, y') \big\|_2^2.
  \label{eq:loss}
\end{equation}
\end{bluebox}

As early steps operate on noise, they tolerate more pruning, whereas late steps require more compute, as they refine details. Sampling can then follow a stage-wise schedule~\citep{Guo_2025_ICCV, diff-es}.
We therefore train two adapters.
The constant adapter is trained on $b \sim \mathcal{U}(0, b_c)$ and uses the same budget at every step.
The schedule adapter is instead trained on scaled reference schedules $\mathbf{b} = \alpha\, \mathbf{b}_{\mathrm{ref}}$, with $\alpha \sim \mathcal{U}(\alpha_{\min}, \alpha_{\max})$, and is conditioned at each timestep on the budget of its stage. Following MosaicDiff~\citep{Guo_2025_ICCV}, we use three stages and $\mathbf{b}_{\mathrm{ref}} = (0.6, 0.04, 0.1)$. For example, on a 50-step grid, removing $40\%$ of the trajectory compute removes $82\%$, $5\%$ and $14\%$ of the per-stage compute.

\subsection{Elastic Deployment}
\label{sec:method:deploy}

We prepare \ours once, offline: we score the units of the dense model through its sampler (\cref{sec:method:scores}), turn the scores into a single ranking (\cref{sec:method:order}), and distill the adapters over sampled budgets (\cref{sec:method:adapter}).
At inference, each step of stage $s$ applies the mask $M(b_s)$ and conditions the adapter on $b_s$.
As all nested sub-networks share the same frozen weights, the budget can change between steps without calibration, and at $b {=} 0$ without the adapter, \ours recovers the dense model exactly.
The same model also serves samplers with fewer steps without retraining, since each sub-network depends only on the budget, and the adapter is trained on timesteps drawn from the whole noise schedule.

\section{Experiments}
\label{sec:pexp}

We first measure the quality degradation our pruned models incur with respect to the dense model, and how guidance affects this gap (\cref{sec:pexp:q1}). We then investigate if, at equal compute, pruning a model is better than sampling it with fewer steps (\cref{sec:pexp:q2}).
Finally, we compare \ours to methods that use a separate set of weights per budget (\cref{sec:pexp:q4}), and ablate the components of our method (\cref{sec:pexp:q5}).

\subsection{Experimental Setup}
\label{sec:pexp:setup}

\noindent\textbf{Models.}
We prune DiT-XL/2~\citep{Peebles_2023_ICCV}, trained with a diffusion loss, and SiT-XL/2~\citep{ma2024sit}, which shares the same architecture but is trained with a flow matching objective. Both models were trained on ImageNet-1k~\citep{deng2009imagenet} at a resolution of $256{\times}256$ and operate on the $4{\times}32{\times}32$ latent of an SD-VAE.

\noindent\textbf{Ranking and adapters.} Each model is scored using its own sampler using $N_x {=} 256$ images and $N_z {=} 4$ probes per image, and we compute the unit ranking for up to $b_{\max} {=} 0.90$. We then train two adapters, as described in \cref{sec:method:adapter}. The constant adapter is trained on $b \sim \mathcal{U}(0, 0.6)$, and the schedule adapter on  $\alpha \sim \mathcal{U}(0.2, 1.5)$, which ranges from $6\%$ to $44\%$ removed.

\noindent\textbf{Sampling and evaluation.}
Unless stated otherwise, we sample DiT-XL/2 with 50 DDIM steps and SiT-XL/2 with 50 Euler steps, using the same initial noise and class labels in every setting. As the best guidance scale depends on the budget, each model and budget uses its best guidance scale. We report the FID-50k~\citep{fid50k}, our primary metric, alongside sFID~\citep{sfid}, Inception Score~\citep{inception-score}, and precision and recall~\citep{precision-recall}, using the ADM evaluator~\citep{adm}.

\noindent\textbf{Compute.}
Generating an image costs $K\, [(1 - b)\, P + U]$ FLOPs, where $K$ is the number of steps, and $P = 236.8$ and $U = 0.48$ GFLOPs are the prunable and fixed costs of one forward pass of either model. Guidance doubles this cost, as it evaluates the network twice per step.

\noindent\textbf{Baselines.}
In \cref{sec:pexp:q4}, we compare with MosaicDiff~\citep{Guo_2025_ICCV}, Diff-ES~\citep{diff-es} and DyDiT~\citep{zhao2024dydit} on DiT-XL/2 with guidance. We use the official released checkpoint for DyDiT, and replicate MosaicDiff and Diff-ES using their official implementations. Every baseline is evaluated using our sampler.

\subsection{How Much Quality Does Pruning Cost?}
\label{sec:pexp:q1}

We first quantify the quality degradation our models incur due to pruning, compared to the dense model. We evaluate pruned models conditioned using the constant budget adapter, from $10\%$ to $60\%$ sparsity at every guidance scale in $\{1.0, 1.5, 1.8, 2.1, 2.5, 3.0, 3.5, 4.0, 4.5, 5.0\}$.
\begin{figure}[!t]
  \centering
  \begin{minipage}[c]{.39\linewidth}
    \captionsetup{justification=raggedright,singlelinecheck=false}
  \caption{\textbf{Pruned models degrade gracefully with tuned guidance.}
  FID-50k of DiT-XL/2 at 50 DDIM steps and SiT-XL/2 at 50 Euler steps, with the guidance scale tuned for each sparsity or fixed at the dense model's best. Labels indicate guidance scales.}
  \label{fig:pexp:sparsity}
  \end{minipage}\hfill
  \begin{minipage}[c]{.57\linewidth}
    \includegraphics[width=\linewidth]{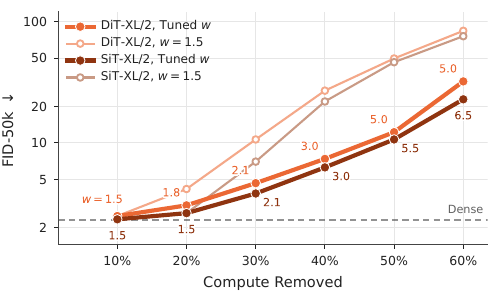}
  \end{minipage}
\end{figure}
We plot the FID-50k of pruned models in \cref{fig:pexp:sparsity}, both under the best per-sparsity guidance and at $w {=} 1.5$, the optimum for the dense model. With tuned guidance, the quality of DiT-XL/2 degrades gradually, by 0.21 and 0.77 FID points at $10\%$ and $20\%$ sparsity. Beyond $30\%$, FID rises sharply, to up to 32.11 at $60\%$ sparsity. SiT-XL/2 degrades more gracefully, remaining within 1.49 points of dense at $30\%$ sparsity, and reaching an FID of 22.85 at $60\%$. Using the dense guidance optimum, FID instead reaches 10.66 and 7.0 for DiT and SiT at $30\%$ sparsity. Overall, we find \emph{pruned models need stronger guidance}, and evaluating them at the dense model's scale underestimates their quality. As stronger guidance can improve FID at the cost of diversity, we report precision and recall across guidance scales in the supplementary. At the dense model's best guidance, pruning mostly lowers precision and has little effect on recall. Stronger guidance recovers this precision but reduces recall: at $40\%$ sparsity, it raises precision from 0.55 to 0.78, close to the dense model's 0.81, while recall falls to 0.40, against 0.59 for the dense model.

\begin{finding}
Pruned models need stronger guidance: with a tuned guidance scale, DiT-XL/2 stays within 2.37 FID of its dense version up to $30\%$ sparsity, and SiT-XL/2 within 1.49.
\end{finding}

\subsection{Pruning or Fewer Steps?}
\label{sec:pexp:q2}

As diffusion and flow-matching models sample over many steps, the simplest way to accelerate them is to take fewer steps. Hence, a pruned model is only worth deploying if, at equal compute, it outperforms the dense model sampled with fewer steps.
To compare the two axes, we fix the compute at the cost of $K_d \in \{8, 12, 15, 20, 30, 40\}$ dense steps and compare the dense DiT-XL/2 at $K_d$ steps with \ours at $K > K_d$ steps, removing a fraction $1 - K_d / K$ of the trajectory compute, up to $43\%$, using the schedule adapter.
Since the best guidance scale grows as the number of steps shrinks, we report each setting at its best measured scale within $w \in \{1.0, 1.5, 1.8, 2.1, 2.5, 3.0, 3.5\}$. We tune the scale for every step count of the dense model, whereas for \ours we tune it only for the best combination of steps and sparsity within each compute budget, chosen at $w {=} 1.8$.
\begin{figure}[!t]
  \centering
  \includegraphics[width=.49\linewidth]{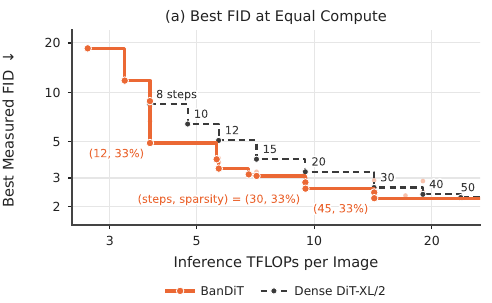}\hfill
  \includegraphics[width=.49\linewidth]{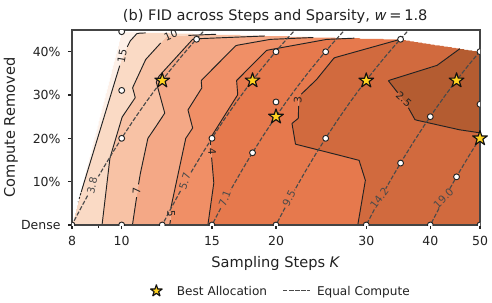}\hspace*{.33333em}
  \caption{\textbf{Up to the cost of 30 dense steps, pruning and taking more steps outperforms the dense model with fewer steps.}
  (a) Lowest measured FID of DiT-XL/2 within compute budgets in TFLOPs, for the dense model, which varies its number of steps, and for \ours, which varies both its steps and its sparsity, with each setting at its best measured scale among $w \in \{1.0, 1.5, 1.8, 2.1, 2.5, 3.0, 3.5\}$.
  (b) FID across steps and sparsity at $w {=} 1.8$, interpolated between the measured dots.
  Dashed lines connect allocations of equal compute, labelled in TFLOPs, and stars mark the best allocation of each budget.}
  \label{fig:pexp:steps}
\end{figure}
As shown in \cref{fig:pexp:steps}a, pruning outperforms taking fewer steps up to the cost of 30 dense steps. At the cost of 8 dense steps, for example, removing a third of the compute and taking 12 steps lowers FID from 8.44 to 4.90.
\Cref{fig:pexp:steps}b shows that the best allocation removes a fifth to a third of the compute, while removing more raises FID again. At the cost of 30 dense steps, \ours matches the dense model at 50 steps with $40\%$ less compute.

\begin{finding}
Up to the cost of 30 dense steps, pruning and taking more steps outperforms sampling the dense model with fewer steps, with gains increasing as compute is reduced.
Hence, pruning and reducing the number of steps are complementary, and combining them yields a better trade-off than reducing steps alone.
\end{finding}

\subsection{Comparison with Per-Budget Methods}
\label{sec:pexp:q4}

\begin{figure}[!t]
  \centering
  \includegraphics[width=\textwidth]{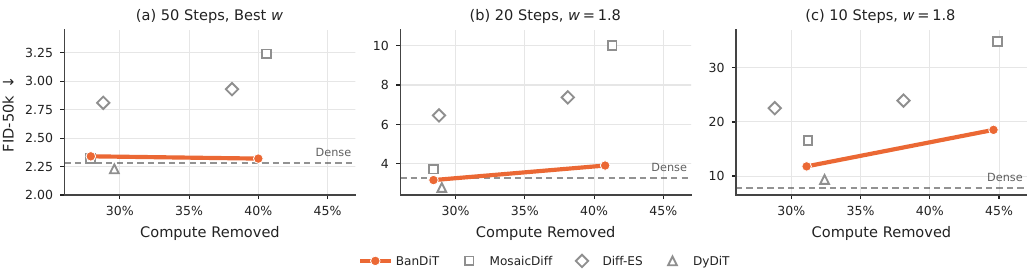}
  \captionsetup{skip=18pt}
  \caption{\textbf{One frozen model matches or outperforms per-budget pruning methods, and the margin widens as fewer steps are taken.}
  FID-50k of DiT-XL/2 versus the removed compute, at (a) 50 steps with each model at its best guidance scale, and at (b) 20 and (c) 10 steps with $w = 1.8$. At about $40\%$ removed compute and 20 steps, \ours reaches an FID of 3.90, against 7.37 for Diff-ES and 10.01 for MosaicDiff.
  Only DyDiT, which requires full fine-tuning for each sparsity, leads at the single sparsity it was trained for.}
  \label{fig:pexp:baselines}
\end{figure}

\begin{figure}[t]
  \centering
  \small
  \begin{minipage}[c]{.51\linewidth}
    \captionsetup{font=normalsize,justification=raggedright,singlelinecheck=false,skip=0pt}
  \caption{\textbf{At matched compute, \ours is the most faithful to the dense model.}
  DiT-XL/2 samples at 50 DDIM steps, with every row starting from the same noise and class label. Each pruning method operates at approximately 40\% sparsity and under its best guidance.}
  \label{fig:samples}
  \end{minipage}\hfill
  \begin{minipage}[c]{.45\linewidth}
    \centering\sffamily
    \makebox[.25\linewidth]{Dense}%
    \makebox[.25\linewidth]{MosaicDiff}%
    \makebox[.25\linewidth]{Diff-ES}%
    \makebox[.25\linewidth]{\ours}\par\vspace{2pt}
    \includegraphics[width=\linewidth]{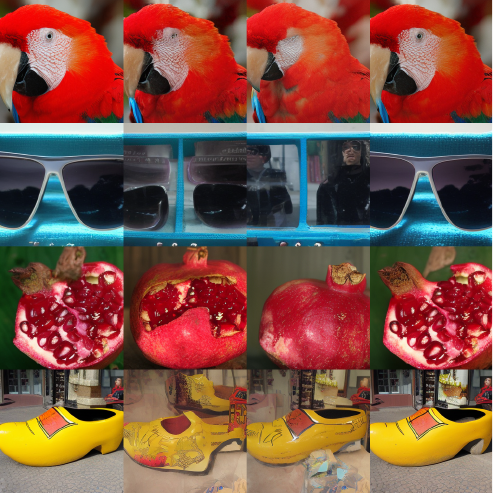}%
  \end{minipage}
\end{figure}

\noindent\textbf{Generation quality.} We now compare our approach against methods that fit separate weights per sparsity and allocate variable compute across steps. Hence, for a fair comparison, we compare such methods to our schedule adapter. We evaluate each method at approximately $30\%$ and $40\%$ sparsity, using 50, 20, and 10 generation steps with one calibration shared across step counts, and plot the FID-50k in \cref{fig:pexp:baselines}. The results show that our method closely matches the dense model at 50 and 20 steps, and, across all settings, outperforms MosaicDiff and Diff-ES, with the gap widening as fewer steps are used.
Furthermore, at $40\%$ sparsity, our method also reaches a higher recall than both.
Only DyDiT outperforms our method, at the cost of full fine-tuning for sparsity. We show selected samples at matched compute in \cref{fig:samples}.

\noindent\textbf{Optimization and deployment.} We next compare the cost of supporting several sparsities. \ours only requires 5.3 A6000 GPU-hours to produce a single model covering any sparsity up to $40\%$, whereas every additional supported sparsity costs 1.3 GPU-hours for MosaicDiff, 21 GPU-hours for Diff-ES and a full fine-tuning run of 150k to 200k steps for DyDiT.
Diff-ES further requires a one-time calibration of 5.2 GPU-hours, producing a 55.8\,GB weight bank.
Storage follows the same trend, as MosaicDiff and Diff-ES keep separate weights for every stage and already require 3.6 and 7.2\,GB at $30\%$ sparsity, while each additional sparsity adds 1.4 to 2.7\,GB for MosaicDiff, 1.1 to 1.8\,GB for Diff-ES and 2.7\,GB for DyDiT.
In contrast, \ours stores 2.73\,GB for every sparsity, only 0.03\,GB more than the dense model.

\begin{finding}
One frozen model matches or outperforms per-budget pruning methods at both evaluated sparsities, with gains growing as the number of steps shrinks, and is only outperformed by DyDiT, which requires full fine-tuning for each sparsity.
\end{finding}

\FloatBarrier
\subsection{Ablations}
\label{sec:pexp:q5}

\begin{table}[t]
  \centering
  \small
  \renewcommand{\arraystretch}{1.0}
  \captionsetup{justification=raggedright,singlelinecheck=false}
  \begin{minipage}[t]{.46\linewidth}\vspace{0pt}\centering
  \caption{\textbf{Ablations.}
  FID-50k of DiT-XL/2 at 50 steps and $40\%$ sparsity, with the constant adapter and the schedule adapter at their best guidance, i.e., $w = 3.0$ and $w = 2.1$, respectively, while varying one component at a time.}
  \label{tab:pexp:ablations}
  \begin{tabular}{@{}FcE@{}}
    \toprule
    & Constant & Schedule \\
    \midrule
    \rowcolor{oursrow} \ours (default) & 7.37 & 2.32 \\
    \midrule
    \multicolumn{3}{@{}l}{\textit{Ranking}} \\
    \quad Random & 28.84 & 4.80 \\
    \quad Weight magnitude & 15.05 & 4.33 \\
    \quad No cross terms & 6.47 & 2.50 \\
    \multicolumn{3}{@{}l}{\textit{Adapter}} \\
    \quad None & 51.90 & 192.31 \\
    \quad No unit scales & 8.22 & 2.22 \\
    \multicolumn{3}{@{}l}{\textit{Estimator probes}} \\
    \quad $N_z = 2$ & 7.37 & 2.29 \\
    \quad $N_z = 1$ & 7.35 & 2.25 \\
    \multicolumn{3}{@{}l}{\textit{Estimator images}} \\
    \quad $N_x = 128$ & 7.51 & 2.34 \\
    \quad $N_x = 64$ & 7.92 & 2.29 \\
    \quad $N_x = 32$ & 8.94 & 2.26 \\
    \bottomrule
  \end{tabular}
  \end{minipage}\hfill
  \begin{minipage}[t]{.51\linewidth}\vspace{0pt}\centering
  \caption{\textbf{A constant adapter trained on deeper budgets can also follow the schedule.}
  FID-50k of DiT-XL/2 at 50 steps under the best guidance, sampling at either a constant budget or on a schedule, using adapters trained on constant budget or on a schedule. Constant adapters are trained on $b \sim \mathcal{U}(0, b_{\mathrm{hi}})$.}
  \label{tab:pexp:where}
  \setlength{\tabcolsep}{4pt}
  \begin{threeparttable}
  \begin{tabular}{@{}lccccc@{}}
    \toprule
    & & \multicolumn{2}{c}{$27.9\%$ removed} & \multicolumn{2}{c}{$40\%$ removed} \\
    \cmidrule(lr){3-4} \cmidrule(l){5-6}
    Adapter & $b_{\mathrm{hi}}$ & Constant & Schedule & Constant & Schedule \\
    \midrule
    Constant & 0.6 & 4.13 & 2.35 & 7.37 & 42.21$^\dagger$ \\
    Constant & 0.9 & 3.96 & \textbf{2.31} & 7.09 & \textbf{2.18} \\
    Schedule & -- & -- & 2.34 & -- & 2.32 \\
    \bottomrule
  \end{tabular}
  \begin{tablenotes}[flushleft]
    \footnotesize
    \item $^\dagger$Beyond the training range.
  \end{tablenotes}
  \end{threeparttable}
  \end{minipage}
\end{table}

We ablate the components of our method, namely how the unit ranking is computed, the budget-conditioned adapter, and the number of probes and images used to estimate the unit scores. We report the results for each ablation in \cref{tab:pexp:ablations}.

\noindent\textbf{Ranking quality.} We replace our endpoint saliency with either random scores, scores computed by weight magnitude, or scores computed using our method without taking into account unit interactions. Our method largely outperforms weight magnitude and random scores, while ignoring unit interactions lowers FID with the constant adapter but raises it on a schedule.

\noindent\textbf{Adapter.} We ablate our budget-conditioned adapter, by removing it altogether or removing the per-unit scales. Removing the adapter collapses performance, with FID-50k reaching up to 192.31 on a schedule. Removing the per-unit scales raises FID with the constant adapter, but slightly lowers it on a schedule.

\noindent\textbf{Adapter range.} We test whether the constant adapter can also follow the schedule, by conditioning it on the budget of each stage. As shown in \cref{tab:pexp:where}, the adapter collapses at $40\%$ trajectory sparsity when trained on budgets up to $60\%$, as the noisiest stage of the schedule removes $82\%$ of the compute, which is beyond its training range. Extending the training range to $90\%$ sparsity solves this, with the constant adapter matching the schedule adapter, meaning that a single adapter can serve both constant budgets and schedules.

\noindent\textbf{Estimation probes and images.} We vary the probes $N_z$ and images $N_x$ used for score estimation from their default of 4 and 256. We find that using fewer probes has effectively no impact on generation quality, while using fewer than 128 images impacts the quality of the constant adapter.

\begin{finding}
Removing the adapter collapses generation quality, whereas a single adapter trained on budgets up to $90\%$ can serve both constant budgets and schedules.
The endpoint saliency largely outperforms random and magnitude-based rankings, and score estimation is robust to the number of probes, but moderately sensitive to the number of images.
\end{finding}

\section{Conclusion}
\label{sec:conclusion}

We introduced \ours, which makes a pretrained DiT elastic while keeping its weights frozen.
It ranks every MLP neuron and attention head by its effect on the generated sample, meets any computational budget by removing the lowest-ranked units, and recovers the quality lost to pruning with a single small budget-conditioned adapter.
As all budgets share the same frozen weights, the budget can change from one sampling step to the next, and serving an additional one requires no further storage or training.
On ImageNet, a single frozen DiT-XL/2 with $40\%$ of its compute removed reaches near-dense quality and outperforms MosaicDiff and Diff-ES, which fit separate weights to each budget, by a margin that widens as fewer steps are taken.
Our experiments further show that pruned models need stronger guidance, and that up to the cost of 30 dense steps, pruning and taking more steps outperforms sampling the dense model with fewer steps.

\noindent\textbf{Limitations and future work.}
While quality degrades gracefully up to $30\%$ removed, it drops quickly beyond with a constant budget, even with a tuned guidance scale.
Furthermore, as \ours keeps all of its weights to serve every budget, it reduces computation but not memory.
Other future directions include choosing the budget adaptively for each sample and step, and extending \ours to video generation.

\section*{Acknowledgements}
This research has received funding from the NWO perspectief programma Foundation models for Industry (FIND, Grant No. P23.016, DOI: 
10.61686/HXIII82016), the Dutch Research Council
(NWO) through the OpenBots project (Grant No. 20442, DOI: 10.61686/TYGTC51084), under the
Applied and Engineering Sciences (TTW) research programme and the Horizon Europe project ELLIOT (GA No. 101214398). We thank SURF for the support in using the National Supercomputer Snellius, and DAS-6 for providing compute used to run the experiments presented in this paper.

\FloatBarrier
\setlength{\bibsep}{6pt plus 1pt minus 1pt}
\bibliographystyle{iclr2027_conference}
\bibliography{main}
\clearpage
\appendix
\makeatletter
\renewcommand{\floatpagefraction}{.83}
\renewcommand{\fps@table}{!htbp}
\renewcommand{\fps@figure}{!htbp}
\makeatother

\section{Additional Experiments}
\label{sec:supp:experiments}
\label{sec:exp}

In this section, we first report detailed results for the experiments discussed in the main paper, starting with the interaction between pruning and guidance in \cref{sec:supp:q1} and pruning versus fewer steps in \cref{sec:supp:q2}. In \cref{sec:supp:q4}, we further compare \ours with per-budget methods, including performance at 20 and 10 DDIM steps and on swapped schedules. We then measure the fidelity of pruned models to the dense model in \cref{sec:supp:fidelity}, and test whether a constant adapter can also follow schedules at 20 and 10 steps in \cref{sec:supp:one-adapter}. Next, we isolate the quality of rankings without an adapter in \cref{sec:supp:noadapter}, and measure how pruning translates to practical speedups in \cref{sec:supp:deploy}. Finally, we extend \ours to text-to-image generation with FLUX 3 Image Klein~\citep{bfl2026flux3image} in \cref{sec:supp:flux}.

\subsection{Pruning Cost and Guidance}
\label{sec:supp:q1}
\label{sec:exp:constant}

\begin{figure}
  \centering
  \begin{minipage}[c]{.40\linewidth}
    \captionsetup{justification=raggedright,singlelinecheck=false,skip=0pt}
  \caption{\textbf{The best guidance scale grows with sparsity.}
  FID-50k of DiT-XL/2 at 50 DDIM steps across guidance scales and sparsities, for the dense and \ours models, the latter using the constant adapter. Colors interpolate between the measured scales and sparsities, and the black path traces the best scale of each sparsity.}
  \label{fig:pexp:guidance}
  \end{minipage}\hfill
  \begin{minipage}[c]{.56\linewidth}
    \includegraphics[width=\linewidth]{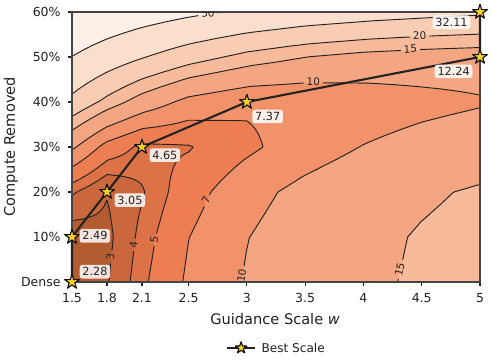}
  \end{minipage}
\end{figure}

\noindent\textbf{Guidance.} In \cref{fig:pexp:guidance,tab:exp:cfg-sweep}, we report the guidance scale sweep for DiT-XL/2, alongside the sFID, Inception Score, precision and recall in \cref{tab:exp:constant} for the best guidance scales shown in \cref{sec:pexp:q1}. As discussed in the main paper, we find that pruned models benefit from stronger guidance. For example, the FID of a $40\%$ sparse model drops from 26.94 at $w = 1.5$, the best guidance for the dense model, to 7.37 at $w = 3.0$. Under the best per-sparsity guidance, precision degrades smoothly, remaining within 0.03 of the dense model at $40\%$ sparsity. In contrast, recall drops more sharply as the best guidance grows, by 0.098 at $30\%$ sparsity.

\noindent\textbf{Precision and recall.} We further report precision and recall at every guidance scale in \cref{tab:exp:pr-guidance}, and find that, at a fixed scale, pruning mainly affects precision, while recall is close to or above that of the dense model. Guidance affects pruned models similarly to the dense model, trading between precision and recall. Comparing our model with per-stage baselines on a schedule, we find that it achieves the highest precision at about $28\%$ sparsity across all guidance scales, while MosaicDiff and Diff-ES have a slightly higher recall. At about $40\%$ sparsity, our model instead achieves the highest recall at all guidance scales but one, and the highest precision up to $w = 2.5$. Overall, \ours performs on par with or better than the baselines in terms of fidelity and diversity.

\begin{table}
  \centering
  \small
  \begin{minipage}[c]{.36\linewidth}
    \captionsetup{justification=raggedright,singlelinecheck=false,skip=0pt}
  \caption{\textbf{Tuning guidance for pruned models preserves precision, at the cost of recall.} Image generation quality metrics for dense and \ours DiT-XL/2 models, each at their best guidance, using 50 DDIM steps. Under tuned guidance, models have a minimal loss in precision at up to $40\%$ sparsity, at the cost of generation diversity.}
  \label{tab:exp:constant}
  \end{minipage}\hfill
  \begin{minipage}[c]{.60\linewidth}
    \centering
    \setlength{\tabcolsep}{3.5pt}
  \adjustbox{max width=\linewidth}{%
  \begin{tabular}{@{}lcc|ccccc@{}}
    \toprule
    Method & Removed & $w^\star$ & FID$\downarrow$ & sFID$\downarrow$ & IS$\uparrow$ & Prec.$\uparrow$ & Rec.$\uparrow$ \\
    \midrule
    Dense DiT-XL/2 & -- & 1.5 & 2.28 & 4.34 & 240.6 & 0.809 & 0.594 \\
    \midrule
    \ours, constant & 10\% & 1.5 & 2.49 & 4.44 & 232.9 & 0.797 & 0.595 \\
          & 20\% & 1.8 & 3.05 & 4.95 & 265.2 & 0.817 & 0.550 \\
          & 30\% & 2.1 & 4.65 & 6.14 & 240.2 & 0.794 & 0.496 \\
          & 40\% & 3.0 & 7.37 & 8.63 & 224.4 & 0.779 & 0.398 \\
          & 50\% & 5.0 & 12.24 & 13.46 & 178.5 & 0.717 & 0.312 \\
          & 60\% & 5.0 & 32.11 & 14.34 & 66.1 & 0.481 & 0.389 \\
    \bottomrule
  \end{tabular}}
  \end{minipage}
\end{table}

\begin{table}
  \centering
  \small
  \caption{\textbf{The best guidance scale depends on model and sparsity.}
  FID-50k of DiT-XL/2 at 50 DDIM steps for the dense model, \ours, and the baselines. Bold indicates the best guidance scale on a per-row basis.}
  \label{tab:exp:cfg-sweep}
  \adjustbox{max width=\linewidth}{%
  \begin{tabular}{@{}Fc|cccccccccE@{}}
    \toprule
    Method & Removed & $w = 1.0$ & 1.5 & 1.8 & 2.1 & 2.5 & 3.0 & 3.5 & 4.0 & 4.5 & 5.0 \\
    \midrule
    Dense DiT-XL/2 & -- & 10.29 & \textbf{2.28} & 2.92 & 4.70 & 7.41 & 10.31 & 12.58 & 14.28 & 15.53 & 16.44 \\
    \midrule
    \ours, constant & 10\% & 11.84 & \textbf{2.49} & 2.76 & 4.36 & 6.96 & 9.90 & 12.23 & 14.01 & 15.33 & 16.31 \\
                    & 20\% & 17.93 & 4.16 & \textbf{3.05} & 3.89 & 6.05 & 8.86 & 11.12 & 13.05 & 14.43 & 15.49 \\
                    & 30\% & 31.80 & 10.66 & 6.14 & \textbf{4.65} & 4.88 & 6.52 & 8.41 & 10.13 & 11.59 & 12.84 \\
                    & 40\% & 53.03 & 26.94 & 18.10 & 12.72 & 8.95 & \textbf{7.37} & 7.39 & 8.02 & 8.87 & 9.64 \\
                    & 50\% & 75.16 & 49.63 & 38.69 & 30.77 & 23.50 & 17.96 & 15.03 & 13.48 & 12.70 & \textbf{12.24} \\
                    & 60\% & 104.65 & 83.93 & 73.33 & 64.43 & 55.15 & 46.79 & 40.95 & 37.00 & 34.17 & \textbf{32.11} \\
    \midrule
    MosaicDiff~\citep{Guo_2025_ICCV} & 27.9\% & 17.63 & 3.86 & \textbf{2.32} & 2.75 & 4.51 & 7.07 & 9.37 & 11.28 & 12.77 & 13.77 \\
    Diff-ES~\citep{diff-es} & 28.8\% & 26.56 & 7.53 & 3.74 & \textbf{2.81} & 3.65 & 5.94 & 8.29 & 10.34 & 12.01 & 13.30 \\
    DyDiT~\citep{zhao2024dydit} & 29.6\% & 12.61 & 2.39 & \textbf{2.23} & 3.46 & 5.75 & 8.53 & 10.77 & 12.44 & 13.80 & 14.80 \\
    \rowcolor{oursrow} \ours, schedule & 27.9\% & 13.95 & 2.89 & \textbf{2.34} & 3.33 & 5.44 & 8.11 & 10.29 & 12.09 & 13.42 & 14.49 \\
    \midrule
    MosaicDiff~\citep{Guo_2025_ICCV} & 40.6\% & 34.03 & 11.52 & 5.91 & 3.60 & \textbf{3.24} & 4.64 & 6.56 & 8.36 & 9.99 & 11.28 \\
    Diff-ES~\citep{diff-es} & 38.1\% & 28.44 & 8.87 & 4.48 & \textbf{2.93} & 3.15 & 4.92 & 6.95 & 8.84 & 10.49 & 11.89 \\
    \rowcolor{oursrow} \ours, schedule & 40.0\% & 18.91 & 4.46 & 2.35 & \textbf{2.32} & 3.56 & 5.74 & 7.77 & 9.59 & 11.01 & 12.12 \\
    \bottomrule
  \end{tabular}}
\end{table}

\begin{table}
  \centering
  \small
  \caption{\textbf{Under fixed guidance, pruning mainly affects precision, while recall stays close to the dense model.} Precision and recall of dense and pruned DiT-XL/2 models, at 50 DDIM steps across guidance scales. We find that pruning mainly affects precision, and guidance can be increased to trade between precision and recall. Against per-stage baselines, \ours reaches the highest precision at about $28\%$ sparsity, and the highest recall at almost every scale at about $40\%$. Bold indicates the metrics for the best per-row guidance scale.}
  \label{tab:exp:pr-guidance}
  \setlength{\tabcolsep}{4pt}
  \adjustbox{max width=\linewidth}{%
  \begin{tabular}{@{}Fc|cccccc|ccccccE@{}}
    \toprule
    & & \multicolumn{6}{c|}{Precision$\uparrow$} & \multicolumn{6}{c}{Recall$\uparrow$} \\
    Method & Removed & $w = 1.5$ & 1.8 & 2.1 & 2.5 & 3.0 & 3.5 & $w = 1.5$ & 1.8 & 2.1 & 2.5 & 3.0 & 3.5 \\
    \midrule
    Dense DiT-XL/2 & -- & \textbf{0.809} & 0.850 & 0.880 & 0.906 & 0.917 & 0.923 & \textbf{0.594} & 0.551 & 0.495 & 0.432 & 0.377 & 0.325 \\
    \midrule
    \ours, constant & 30\% & 0.679 & 0.744 & \textbf{0.794} & 0.838 & 0.871 & 0.891 & 0.584 & 0.545 & \textbf{0.496} & 0.449 & 0.394 & 0.348 \\
                    & 40\% & 0.553 & 0.619 & 0.675 & 0.731 & \textbf{0.779} & 0.809 & 0.575 & 0.534 & 0.494 & 0.450 & \textbf{0.398} & 0.358 \\
    \midrule
    MosaicDiff~\citep{Guo_2025_ICCV} & 27.9\% & 0.754 & \textbf{0.810} & 0.847 & 0.877 & 0.899 & 0.910 & 0.629 & \textbf{0.585} & 0.537 & 0.490 & 0.424 & 0.377 \\
    Diff-ES~\citep{diff-es} & 28.8\% & 0.708 & 0.774 & \textbf{0.824} & 0.860 & 0.889 & 0.904 & 0.639 & 0.594 & \textbf{0.556} & 0.499 & 0.445 & 0.400 \\
    \rowcolor{oursrow} \ours, schedule & 27.9\% & 0.775 & \textbf{0.825} & 0.858 & 0.885 & 0.904 & 0.910 & 0.618 & \textbf{0.576} & 0.528 & 0.483 & 0.408 & 0.362 \\
    \midrule
    MosaicDiff~\citep{Guo_2025_ICCV} & 40.6\% & 0.655 & 0.724 & 0.775 & \textbf{0.823} & 0.860 & 0.879 & 0.646 & 0.604 & 0.575 & \textbf{0.527} & 0.468 & 0.423 \\
    Diff-ES~\citep{diff-es} & 38.1\% & 0.691 & 0.757 & \textbf{0.802} & 0.845 & 0.875 & 0.891 & 0.646 & 0.603 & \textbf{0.562} & 0.513 & 0.463 & 0.417 \\
    \rowcolor{oursrow} \ours, schedule & 40.0\% & 0.729 & 0.783 & \textbf{0.818} & 0.848 & 0.869 & 0.879 & 0.650 & 0.613 & \textbf{0.581} & 0.526 & 0.479 & 0.434 \\
    \bottomrule
  \end{tabular}}
\end{table}

\subsection{Pruning versus Fewer Steps}
\label{sec:supp:q2}

\begin{figure}
  \centering
  \captionsetup{justification=raggedright,singlelinecheck=false,skip=18pt}
  \begin{minipage}[t]{.49\linewidth}
  \includegraphics[width=\linewidth]{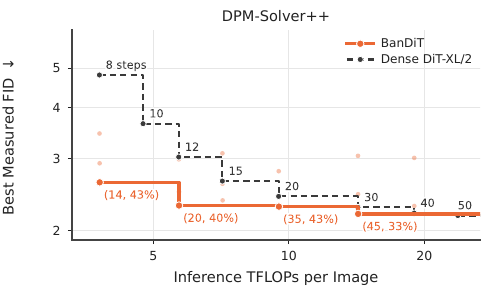}
  \caption{\textbf{Using DPM-Solver++, taking more steps with a sparse model outperforms dense, up to the cost of 30 dense steps.}
  Lowest measured FID of DiT-XL/2 within compute budgets in TFLOPs, using DPM-Solver++ as the solver, for the dense model, varying the number of steps, and \ours, varying both steps and sparsity, with each setting at its best measured guidance scale $w \in \{1.5, 1.8, 2.1\}$. Labels indicate the number of steps and sparsity used by \ours.}
  \label{fig:supp:dpm}
  \end{minipage}\hfill
  \begin{minipage}[t]{.49\linewidth}
  \includegraphics[width=\linewidth]{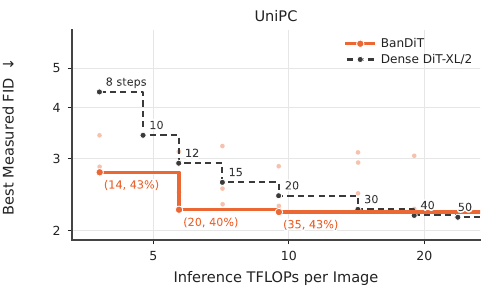}
  \caption{\textbf{Using UniPC, taking more steps with a sparse model outperforms dense, up to the cost of 30 dense steps.}
  Lowest measured FID of DiT-XL/2 within compute budgets in TFLOPs, using UniPC as the solver, for the dense model, varying the number of steps, and \ours, varying both steps and sparsity, with each setting at its best measured guidance scale $w \in \{1.5, 1.8, 2.1\}$. Labels indicate the number of steps and sparsity used by \ours.}
  \label{fig:supp:unipc}
  \end{minipage}
\end{figure}

In \cref{tab:supp:steps}, we report the lowest FID within each compute budget behind \cref{fig:pexp:steps}a, for the dense model and for the best steps-sparsity allocation of \ours, each at its best measured guidance scale. As discussed in the main paper, pruning and taking more steps outperforms the dense model up to the cost of 30 dense steps. For example, at the cost of 12 dense steps, removing a third of the compute and taking 18 steps lowers FID from 5.09 to 3.43. For \ours, we search the best allocation of each budget at $w = 1.8$, and then tune the guidance scale only for that allocation, whereas we tune it for every step count of the dense model. Hence, a more extensive search over allocations and guidance scales may further improve the performance of \ours. We further replicate the experiment using the DPM-Solver++~\citep{lu2025dpmsolverpp} and UniPC~\citep{zhao2023unipc} solvers. The results, plotted in \cref{fig:supp:dpm,fig:supp:unipc}, show that our findings are robust to the solver choice.

\begin{table}
  \centering
  \small
  \begin{minipage}[c]{.40\linewidth}
    \captionsetup{justification=raggedright,singlelinecheck=false,skip=0pt}
  \caption{\textbf{Up to the cost of 30 dense steps, taking more steps with a sparse model outperforms dense.}
  Lowest FID-50k of DiT-XL/2 within each compute budget, specified in dense step equivalents and TFLOPs per image, at the best measured guidance scale $w^\star$. For \ours, we report the steps and sparsity of the best allocation within each budget.}
  \label{tab:supp:steps}
  \end{minipage}\hfill
  \begin{minipage}[c]{.56\linewidth}
    \centering
  \setlength{\tabcolsep}{4pt}
  \adjustbox{max width=\linewidth}{%
  \begin{tabular}{@{}cc|cc|cccc@{}}
    \toprule
    & & \multicolumn{2}{c|}{Dense} & \multicolumn{4}{c}{\ours} \\
    Step Budget & TFLOPs & FID$\downarrow$ & $w^\star$ & Steps & Removed & FID$\downarrow$ & $w^\star$ \\
    \midrule
    8  & 3.80  & 8.44 & 3.0 & 12 & 33\% & \textbf{4.90} & 2.1 \\
    12 & 5.69  & 5.09 & 2.1 & 18 & 33\% & \textbf{3.43} & 2.1 \\
    15 & 7.12  & 3.91 & 1.8 & 20 & 25\% & \textbf{3.09} & 1.8 \\
    20 & 9.49  & 3.27 & 1.8 & 30 & 33\% & \textbf{2.58} & 1.8 \\
    30 & 14.24 & 2.62 & 1.5 & 45 & 33\% & \textbf{2.26} & 1.8 \\
    40 & 18.98 & \textbf{2.39} & 1.5 & 50 & 20\% & 2.47 & 1.5 \\
    50 & 23.73 & 2.28 & 1.5 & -- & -- & -- & -- \\
    \bottomrule
  \end{tabular}}
  \end{minipage}
\end{table}

\FloatBarrier
\subsection{Comparison with Per-Budget Methods}
\label{sec:supp:q4}
\label{sec:exp:sota}

In \cref{tab:rq1:main,tab:exp:steps,tab:exp:steps10}, we report the sFID, Inception Score, precision and recall of every method at 50, 20 and 10 steps, alongside the FID, also plotted in \cref{fig:pexp:baselines}. We compare the baselines to \ours using the schedule adapter, at about $28\%$ and $40\%$ sparsity. We report performance under the best guidance for 50-step generation, and under $w = 1.8$ for 20- and 10-step generation. At both sparsities, \ours performs similarly to or better than the stage-wise baselines on every metric, while requiring only a single set of weights. This advantage widens as fewer steps are taken. For example, \ours outperforms both stage-wise baselines at $40\%$ sparsity on every metric at both 20 and 10 steps. In contrast, at about $28\%$ sparsity, DyDiT leads on every metric, except recall at 50 and 20 steps, at the cost of full fine-tuning for every sparsity. Furthermore, DyDiT cannot be compiled, as it processes a different number of tokens for every input, and runs slower than the dense model at batch size 1, as shown in \cref{sec:supp:deploy}.

\newenvironment{appendixtable}[5][1.32]{%
  \begin{table}
  \centering
  \small
  \begin{minipage}[c]{\dimexpr.97\linewidth-#2\linewidth\relax}
    \captionsetup{justification=raggedright,singlelinecheck=false,skip=0pt}
  \caption{#5}\label{#4}
  \end{minipage}\hfill
  \begin{minipage}[c]{#2\linewidth}
    \centering
    \setlength{\tabcolsep}{#3}
    \renewcommand{\arraystretch}{#1}
}{%
  \end{minipage}
  \end{table}
}

\begin{appendixtable}{.65}{3pt}{tab:rq1:main}{%
  \textbf{At 50 steps, \ours performs similarly to or better than stage-wise baselines with a single set of weights.}
  Generation quality of DiT-XL/2 at 50 DDIM steps for the dense model, the baselines and \ours using the schedule adapter, at about $28\%$ and $40\%$ sparsity, with every model at its best guidance scale $w^\star$.}
  \adjustbox{max width=\linewidth}{%
  \begin{tabular}{@{}F|ccccccE@{}}
    \toprule
    Method & Removed & $w^\star$ & FID$\downarrow$ & sFID$\downarrow$ & IS$\uparrow$ & Prec.$\uparrow$ & Rec.$\uparrow$ \\
    \midrule
    Dense DiT-XL/2 & -- & 1.5 & 2.28 & 4.34 & 240.6 & 0.809 & 0.594 \\
    \midrule
    MosaicDiff~\citep{Guo_2025_ICCV} & 27.9\% & 1.8 & 2.32 & 4.63 & 255.5 & 0.810 & \textbf{0.585} \\
    Diff-ES~\citep{diff-es} & 28.8\% & 2.1 & 2.81 & 5.19 & 274.9 & 0.824 & 0.556 \\
    DyDiT~\citep{zhao2024dydit} & 29.6\% & 1.8 & \textbf{2.23} & \textbf{4.29} & \textbf{289.8} & \textbf{0.826} & 0.581 \\
    \rowcolor{oursrow} \ours & 27.9\% & 1.8 & 2.34 & 4.50 & 268.0 & 0.825 & 0.576 \\
    \midrule
    MosaicDiff~\citep{Guo_2025_ICCV} & 40.6\% & 2.5 & 3.24 & 5.56 & \textbf{294.3} & \textbf{0.823} & 0.527 \\
    Diff-ES~\citep{diff-es} & 38.1\% & 2.1 & 2.93 & 5.45 & 259.8 & 0.802 & 0.562 \\
    \rowcolor{oursrow} \ours & 40.0\% & 2.1 & \textbf{2.32} & \textbf{4.52} & 282.7 & 0.818 & \textbf{0.581} \\
    \bottomrule
  \end{tabular}}
\end{appendixtable}

\begin{appendixtable}{.65}{4.5pt}{tab:exp:steps}{%
  \textbf{At 20 steps, \ours outperforms MosaicDiff and Diff-ES at both sparsities.}
  Generation quality of DiT-XL/2 at 20 DDIM steps and $w = 1.8$, for the dense model, the baselines and \ours using the schedule adapter.}
  \adjustbox{max width=\linewidth}{%
  \begin{tabular}{@{}F|cccccE@{}}
    \toprule
    Method & Removed & FID$\downarrow$ & sFID$\downarrow$ & IS$\uparrow$ & Prec.$\uparrow$ & Rec.$\uparrow$ \\
    \midrule
    Dense DiT-XL/2 & -- & 3.27 & 5.36 & 281.6 & 0.838 & 0.521 \\
    \midrule
    MosaicDiff~\citep{Guo_2025_ICCV} & 28.4\% & 3.72 & 5.30 & 232.2 & 0.785 & \textbf{0.568} \\
    Diff-ES~\citep{diff-es} & 28.8\% & 6.45 & 6.70 & 196.4 & 0.739 & \textbf{0.568} \\
    DyDiT~\citep{zhao2024dydit} & 29.0\% & \textbf{2.78} & \textbf{4.75} & \textbf{272.8} & \textbf{0.812} & 0.562 \\
    \rowcolor{oursrow} \ours & 28.4\% & 3.16 & 5.28 & 248.5 & 0.806 & 0.557 \\
    \midrule
    MosaicDiff~\citep{Guo_2025_ICCV} & 41.3\% & 10.01 & 7.20 & 161.9 & 0.677 & 0.575 \\
    Diff-ES~\citep{diff-es} & 38.1\% & 7.37 & 6.88 & 183.9 & 0.724 & 0.581 \\
    \rowcolor{oursrow} \ours & 40.8\% & \textbf{3.90} & \textbf{5.25} & \textbf{213.5} & \textbf{0.757} & \textbf{0.601} \\
    \bottomrule
  \end{tabular}}
\end{appendixtable}

\begin{appendixtable}{.65}{4.5pt}{tab:exp:steps10}{%
  \textbf{At 10 steps, \ours outperforms MosaicDiff and Diff-ES at both sparsities.}
  Generation quality of DiT-XL/2 at 10 DDIM steps and $w = 1.8$, for the dense model, the baselines and \ours using the schedule adapter.}
  \adjustbox{max width=\linewidth}{%
  \begin{tabular}{@{}F|cccccE@{}}
    \toprule
    Method & Removed & FID$\downarrow$ & sFID$\downarrow$ & IS$\uparrow$ & Prec.$\uparrow$ & Rec.$\uparrow$ \\
    \midrule
    Dense DiT-XL/2 & -- & 7.78 & 11.22 & 214.2 & 0.746 & 0.474 \\
    \midrule
    MosaicDiff~\citep{Guo_2025_ICCV} & 31.2\% & 16.58 & 12.64 & 143.4 & 0.620 & 0.518 \\
    Diff-ES~\citep{diff-es} & 28.8\% & 22.55 & 15.84 & 122.3 & 0.574 & 0.503 \\
    DyDiT~\citep{zhao2024dydit} & 32.4\% & \textbf{9.37} & \textbf{9.88} & \textbf{193.5} & \textbf{0.690} & \textbf{0.522} \\
    \rowcolor{oursrow} \ours & 31.1\% & 11.79 & 11.74 & 163.6 & 0.669 & 0.516 \\
    \midrule
    MosaicDiff~\citep{Guo_2025_ICCV} & 44.9\% & 34.85 & 19.63 & 83.9 & 0.472 & 0.533 \\
    Diff-ES~\citep{diff-es} & 38.1\% & 23.95 & 15.40 & 115.1 & 0.559 & 0.521 \\
    \rowcolor{oursrow} \ours & 44.6\% & \textbf{18.54} & \textbf{12.16} & \textbf{124.4} & \textbf{0.581} & \textbf{0.564} \\
    \bottomrule
  \end{tabular}}
\end{appendixtable}

\noindent\textbf{Swapping schedules.} At about $28\%$ sparsity, \ours and MosaicDiff share nearly the same per-stage schedule, i.e., the official allocation of MosaicDiff, which we use as our reference schedule. At about $40\%$ sparsity, however, we obtain our schedule by scaling the reference schedule, while MosaicDiff uses a different one. We therefore control for the schedule by running each method on the schedule of the other. To do so, we train our schedule adapter on the MosaicDiff schedule and calibrate MosaicDiff on ours. We report the results in \cref{tab:supp:swap}, and find that \ours outperforms MosaicDiff on either schedule. For example, on the MosaicDiff schedule, \ours reaches an FID of 2.49 against 3.24 at 50 steps, and 3.19 against 4.46 at 20 steps. On our schedule, MosaicDiff improves to 2.93 and 3.94, respectively, closing only about a third of its gap to \ours.

\begin{table}
  \centering
  \small
  \caption{\textbf{\ours outperforms MosaicDiff regardless of the schedule.} Generation quality of DiT-XL/2 pruned to about $40\%$ trajectory sparsity with \ours and MosaicDiff, running each method on both per-stage schedules, under the best measured guidance scale $w^\star$.}
  \label{tab:supp:swap}
  \setlength{\tabcolsep}{4pt}
  \adjustbox{max width=\textwidth}{%
  \begin{tabular}{@{}Fl|ccccccc|ccccccE@{}}
    \toprule
    & & \multicolumn{7}{c|}{50 steps} & \multicolumn{7}{c}{20 steps} \\
    Method & Schedule & Removed & $w^\star$ & FID$\downarrow$ & sFID$\downarrow$ & IS$\uparrow$ & Prec.$\uparrow$ & Rec.$\uparrow$ & Removed & $w^\star$ & FID$\downarrow$ & sFID$\downarrow$ & IS$\uparrow$ & Prec.$\uparrow$ & Rec.$\uparrow$ \\
    \midrule
    MosaicDiff~\citep{Guo_2025_ICCV} & MosaicDiff & 40.6\% & 2.5 & 3.24 & 5.56 & \textbf{294.3} & \textbf{0.823} & 0.527 & 41.3\% & 2.5 & 4.46 & 7.53 & 262.2 & 0.794 & 0.498 \\
    MosaicDiff~\citep{Guo_2025_ICCV} & \ours & 40.0\% & 2.1 & 2.93 & 5.05 & 252.1 & 0.790 & 0.572 & 40.8\% & 2.5 & 3.94 & 6.37 & \textbf{274.0} & \textbf{0.803} & 0.510 \\
    \midrule
    \rowcolor{oursrow} \ours & MosaicDiff & 40.6\% & 2.1 & 2.49 & 4.63 & 272.2 & 0.805 & 0.578 & 41.3\% & 2.1 & 3.19 & \textbf{5.09} & 257.4 & 0.789 & \textbf{0.566} \\
    \rowcolor{oursrow} \ours & \ours & 40.0\% & 2.1 & \textbf{2.32} & \textbf{4.52} & 282.7 & 0.818 & \textbf{0.581} & 40.8\% & 2.1 & \textbf{3.03} & 5.19 & 258.0 & 0.799 & 0.561 \\
    \bottomrule
  \end{tabular}}
\end{table}

\FloatBarrier
\subsection{Fidelity to the Dense Model}
\label{sec:supp:fidelity}

In \cref{tab:supp:fidelity}, we measure how faithful models pruned with \ours and the baselines are to the dense model. To do so, we generate 2016 images with each model, using the same noise and class labels, 50 DDIM steps and $w = 1.5$. We then measure the distance to the dense samples in terms of latent MSE, AlexNet LPIPS~\citep{zhang2018lpips} and PSNR. We find that \ours is the closest to the dense model at both sparsities and under every metric.

\begin{appendixtable}[1.05]{.63}{4pt}{tab:supp:fidelity}{%
  \textbf{\ours is the most faithful to the dense model.}
  Average distance of 2016 images generated with pruned DiT-XL/2 models to dense samples at 50 DDIM steps and $w = 1.5$, using the same initial noise and class label. We use the schedule adapter for \ours.}
  \begin{tabular}{@{}Fc|ccE@{}}
    \toprule
    Method & Removed & Latent MSE$\downarrow$ & LPIPS$\downarrow$ & PSNR$\uparrow$ \\
    \midrule
    MosaicDiff~\citep{Guo_2025_ICCV} & 27.9\% & 0.074 & 0.191 & 22.27 \\
    Diff-ES~\citep{diff-es} & 28.8\% & 0.079 & 0.224 & 21.30 \\
    DyDiT~\citep{zhao2024dydit} & 29.6\% & 0.068 & 0.193 & 21.81 \\
    \rowcolor{oursrow} \ours & 27.9\% & \textbf{0.059} & \textbf{0.161} & \textbf{23.09} \\
    \midrule
    MosaicDiff~\citep{Guo_2025_ICCV} & 40.6\% & 0.117 & 0.289 & 19.32 \\
    Diff-ES~\citep{diff-es} & 38.1\% & 0.109 & 0.269 & 19.96 \\
    \rowcolor{oursrow} \ours & 40.0\% & \textbf{0.100} & \textbf{0.241} & \textbf{20.26} \\
    \bottomrule
  \end{tabular}
\end{appendixtable}

\subsection{Is a Schedule Adapter Needed?}
\label{sec:supp:one-adapter}

In \cref{tab:pexp:where}, we show that a constant adapter trained on budgets up to $90\%$ can follow the schedules of \ours, matching the schedule adapter at 50 steps under the best guidance. We extend this comparison to 20 and 10 steps at $w = 1.8$ in \cref{tab:supp:one-adapter}. We find that, at about $28\%$ sparsity, the constant adapter matches the schedule adapter at every number of steps, even though it was never trained on schedules. In contrast, at about $40\%$ sparsity, the schedule adapter leads by 0.24 FID at 50 steps to 1.23 at 10 steps. Tuning the guidance scale might close most of this gap, as under the best guidance, the constant adapter outperforms the schedule adapter at 50 steps in \cref{tab:pexp:where}. This suggests that, in practice, users could train a single constant adapter on budgets up to $90\%$ and use it to search for the best schedule for each budget.

\begin{appendixtable}[1.05]{.46}{14pt}{tab:supp:one-adapter}{%
  \textbf{Under fixed guidance, a constant adapter matches the schedule adapter at about $28\%$ sparsity.}
  FID-50k of DiT-XL/2 at $w = 1.8$ and 50, 20 and 10 DDIM steps on the per-stage schedules of \ours, using the constant adapter trained on ${b \sim \mathcal{U}(0, 0.9)}$, or the schedule adapter.}
  \begin{tabular}{@{}lc|cc@{}}
    \toprule
    Steps & Removed & Constant & Schedule \\
    \midrule
    50 & 27.9\% & \textbf{2.30} & 2.34 \\
       & 40.0\% & 2.59 & \textbf{2.35} \\
    \midrule
    20 & 28.4\% & 3.18 & \textbf{3.16} \\
       & 40.8\% & 4.38 & \textbf{3.90} \\
    \midrule
    10 & 31.1\% & \textbf{11.72} & 11.79 \\
       & 44.6\% & 19.77 & \textbf{18.54} \\
    \bottomrule
  \end{tabular}
\end{appendixtable}

\subsection{Ranking Quality}
\label{sec:supp:noadapter}

In \cref{tab:supp:noadapter}, we isolate the quality of rankings by measuring the FID-50k of pruned models without our budget-conditioned adapter. We find that random and magnitude pruning produce collapsed models already at $5\%$ sparsity. Criteria computed on single network evaluations, i.e., the Taylor saliency of Diff-Pruning~\citep{fang2023structural} and the activation-aware score of Wanda, remain usable at $5\%$, but degrade sharply beyond, reaching an FID of 28.57 and 49.64 at $10\%$ sparsity. In contrast, our endpoint saliency ranking is on par with the dense model at $5\%$ removed and degrades gradually beyond, reaching 3.12 at $10\%$ and 38.52 at $30\%$ sparsity.

\begin{appendixtable}[1.05]{.46}{8pt}{tab:supp:noadapter}{%
  \textbf{Without an adapter, only the endpoint saliency ranking of \ours preserves quality at shallow sparsity.}
  FID-50k of DiT-XL/2 at 50 DDIM steps and $w = 1.5$, pruned with each ranking without our budget-conditioned adapter. Magnitude, Diff-Pruning and Wanda prune every block uniformly, as in their original implementations.}
  \begin{tabular}{@{}F|cccE@{}}
    \toprule
    Ranking & 5\% & 10\% & 20\% & 30\% \\
    \midrule
    Random & 100.35 & 203.32 & 272.46 & 308.43 \\
    Magnitude & 77.38 & 282.07 & 156.53 & 216.24 \\
    Diff-Pruning & 6.04 & 28.57 & 104.23 & 210.01 \\
    Wanda & 10.32 & 49.64 & 168.76 & 234.05 \\
    \rowcolor{oursrow} \ours & \textbf{2.29} & \textbf{3.12} & \textbf{11.33} & \textbf{38.52} \\
    \bottomrule
  \end{tabular}
\end{appendixtable}

\subsection{Does Pruning Translate to Speedups?}
\label{sec:supp:deploy}
\label{sec:exp:deploy}

In \cref{tab:rq3:cost}, we report the speedup of \ours, Diff-ES and MosaicDiff at about $40\%$ sparsity, and of DyDiT at about $30\%$ sparsity, excluding VAE decoding. Every method, including the dense model, uses the same inference optimizations, i.e., we use bf16 weights, group the query, key and value rows of each head, pad MLP widths to a multiple of 64 and compile a model for every stage, using \texttt{reduce-overhead} compilation in PyTorch. We find that \ours runs the fastest at batch size 32, $1.49\times$ faster than the dense model, and is slightly slower than MosaicDiff and Diff-ES at batch size 1. DyDiT cannot be compiled, as it processes a different number of tokens for every input, so we compare it with the dense model run in eager mode. We find that it is slower than the dense model at batch size 1, and only $1.07\times$ faster at batch size 32.

\begin{appendixtable}{.52}{4pt}{tab:rq3:cost}{%
  \textbf{At batch size 32, \ours is the fastest pruned model.}
  Speedups of pruned DiT-XL/2 models over dense for 50-step generation on one NVIDIA A6000, excluding VAE decoding, under \texttt{reduce-overhead} compilation. As DyDiT cannot be compiled, we compare it with the dense model run eagerly.}
  \begin{tabular}{@{}Fc|cE@{}}
    \toprule
    Method & Removed & Batch 1 & Batch 32 \\
    \midrule
    Dense DiT-XL/2 & -- & $1.00\times$ & $1.00\times$ \\
    \midrule
    MosaicDiff~\citep{Guo_2025_ICCV} & 40.6\% & \textbf{1.27}$\times$ & 1.47$\times$ \\
    Diff-ES~\citep{diff-es} & 38.1\% & \textbf{1.27}$\times$ & 1.44$\times$ \\
    DyDiT~\citep{zhao2024dydit} & 29.6\% & 0.70$\times$ & 1.07$\times$ \\
    \rowcolor{oursrow} \ours & 40.0\% & 1.18$\times$ & \textbf{1.49}$\times$ \\
    \bottomrule
  \end{tabular}
\end{appendixtable}

\subsection{Text-to-Image Generation}
\label{sec:supp:flux}

\begin{figure}
  \centering
  \small
  \offinterlineskip
  \newcommand{\fluxrow}[2]{\rotatebox{90}{\makebox[.121875\linewidth]{\sffamily #1}}\hspace{2pt}%
    \includegraphics[width=.975\linewidth]{media/flux-samples-#2.jpg}\par}%
  \fluxrow{Dense}{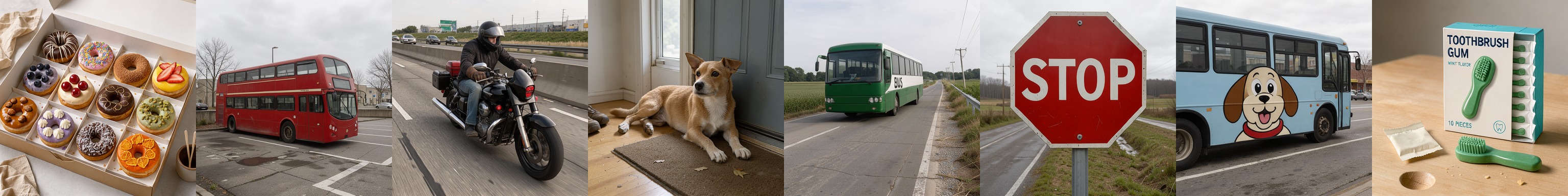}
  \fluxrow{MosaicDiff}{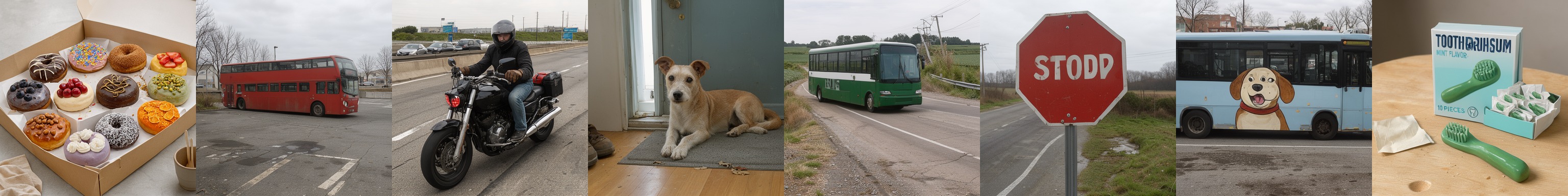}
  \fluxrow{\ours}{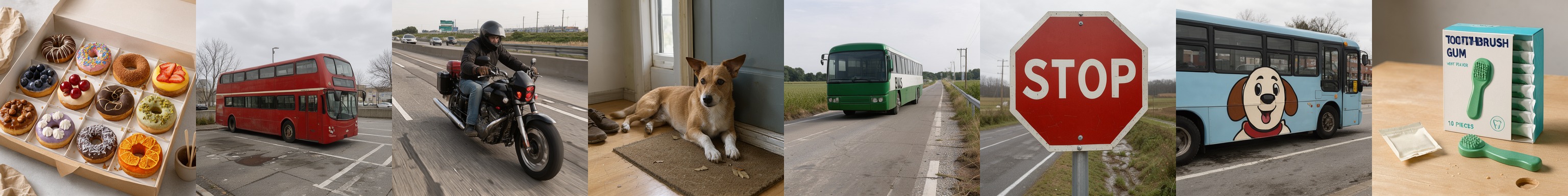}
  \caption{\textbf{On FLUX 3 Image Klein, \ours preserves the composition of the dense sample.} FLUX 3 Image Klein samples at 16 steps, generated from COCO 2014 validation captions, for the dense model, MosaicDiff and \ours using the schedule adapter at about $40\%$ sparsity, with every column sharing the same prompt and initial noise.}
  \label{fig:supp:flux-samples}
\end{figure}

In this section, we extend \ours to FLUX 3 Image Klein, a modern step-distilled text-to-image MMDiT trained with a flow matching objective, which generates $512{\times}512$ images in 16 steps without classifier-free guidance.

\noindent\textbf{Scoring and adapters.} Similarly to DiT-XL/2, we prune attention heads and MLP neurons, with unit costs computed as described in \cref{sec:supp:cost}. We score units through the 16-step sampler on 256 prompts from the training split of COCO 2014~\citep{lin2014coco,chen2015coco}, using 4 probes per image. We then train a schedule adapter on $\alpha \cdot (42.75\%, 42.75\%, 0\%)$ with $\alpha \sim \mathcal{U}(0.2, 1.5)$, splitting the generation trajectory into three stages of 4, 11 and 1 steps, removing the same share of compute in the first two stages and always running the last step dense. We follow the DiT-XL/2 recipe, sampling half of each batch from 80472 COCO 2014 training images, and the other half from 2048 dense 16-step trajectories generated from COCO 2014 training captions. At evaluation, we use the schedules $(32\%, 32\%, 0\%)$ and $(42\%, 43\%, 0\%)$ for $30.0\%$ and $40.1\%$ sparsity, respectively.

\noindent\textbf{Baseline.} We compare \ours to MosaicDiff, calibrating the per-stage models on 1024 COCO 2014 training images, using per-stage sparsities of $(33.3\%, 33.3\%, 0\%)$ and $(42.6\%, 43.6\%, 0\%)$. Under our accounting, these remove $(31.9\%, 31.9\%, 0\%)$ and $(42.3\%, 42.9\%, 0\%)$ of the prunable compute of each stage, equivalent to $29.9\%$ and $40.1\%$ of the trajectory compute.

\noindent\textbf{Evaluation.} We mainly report the FID-10k between images generated from COCO 2014 validation captions and their real counterparts, center-cropped to $512{\times}512$, alongside ImageReward~\citep{xu2023imagereward}. We further evaluate dense and pruned models on GenEval~\citep{ghosh2023geneval}. For generation, we rewrite each prompt with the prompt upsampler of FLUX 3 Image Klein, and use the original prompts to measure ImageReward and the GenEval score.

\begin{figure}
  \centering
  \begin{minipage}[c]{.40\linewidth}
    \captionsetup{justification=raggedright,singlelinecheck=false,skip=0pt}
  \caption{\textbf{On FLUX 3 Image Klein, pruning unlocks budgets between dense step counts.} Highest ImageReward of FLUX 3 Image Klein within each compute budget, on 1024 COCO 2014 validation prompts, for the dense model, varying the number of steps from 1 to 16, and \ours, varying both steps and sparsity with the schedule adapter. Compute is in inference TFLOPs per image, excluding the text encoder and autoencoder.}
  \label{fig:supp:flux-iso}
  \end{minipage}\hfill
  \begin{minipage}[c]{.56\linewidth}
    \includegraphics[width=\linewidth]{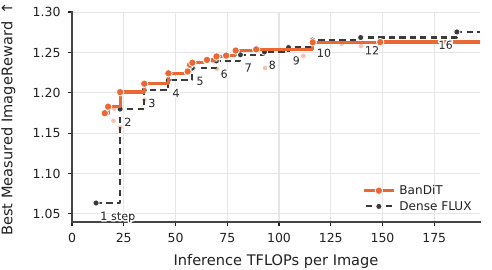}
  \end{minipage}
\end{figure}

\noindent\textbf{Results.} In \cref{tab:supp:flux}, we report the FID, ImageReward and GenEval scores of FLUX 3 Image Klein at about $30\%$ and $40\%$ sparsity. With the schedule adapter, \ours matches the FID of the dense model at both sparsities, and reaches a lower FID and a higher GenEval score than MosaicDiff, while MosaicDiff reaches a marginally higher ImageReward at $30\%$. However, as FLUX 3 Image Klein is step-distilled, its ImageReward also degrades gracefully when fewer steps are taken, as shown in \cref{fig:supp:flux-iso}. We nonetheless find that, for this model, pruning can trade compute for quality in a more fine-grained way than taking fewer steps, by providing budgets between dense step counts.

\noindent\textbf{Fidelity to dense.} As the FID and ImageReward of MosaicDiff and \ours are close, we also measure how much each sample deviates from the dense 16-step sample, using the same prompt and noise, over the first 1024 COCO 2014 validation prompts, and report the results in \cref{tab:supp:flux-fidelity}. We find that \ours is significantly more faithful to dense than MosaicDiff at both sparsities as, e.g., we achieve an AlexNet LPIPS of 0.261 versus 0.380 for MosaicDiff at $40\%$ sparsity. Qualitatively, while MosaicDiff often changes the layout or pose of the dense sample, \ours mostly preserves its composition, as shown in \cref{fig:supp:flux-samples}.

\begin{appendixtable}{.63}{3pt}{tab:supp:flux}{%
  \textbf{On FLUX 3 Image Klein, \ours matches the FID of the dense model.}
  Generation quality of FLUX 3 Image Klein at 16 steps for the dense model, MosaicDiff and \ours using the schedule adapter. \ours reaches a lower FID than MosaicDiff at both sparsities and leads on every metric at $40\%$.}
  \begin{tabular}{@{}F|cccE@{}}
    \toprule
    Method & Removed & FID$\downarrow$ & ImageReward$\uparrow$ & GenEval$\uparrow$ \\
    \midrule
    Dense & -- & 21.21 & 1.274 & 0.862 \\
    \midrule
    MosaicDiff~\citep{Guo_2025_ICCV} & 29.9\% & 22.37 & \textbf{1.269} & 0.867 \\
    \rowcolor{oursrow} \ours & 30.0\% & \textbf{21.20} & 1.262 & \textbf{0.870} \\
    \midrule
    MosaicDiff~\citep{Guo_2025_ICCV} & 40.1\% & 22.68 & 1.239 & 0.860 \\
    \rowcolor{oursrow} \ours & 40.1\% & \textbf{21.06} & \textbf{1.251} & \textbf{0.870} \\
    \bottomrule
  \end{tabular}
\end{appendixtable}

\begin{appendixtable}{.63}{5pt}{tab:supp:flux-fidelity}{%
  \textbf{On FLUX 3 Image Klein, \ours is more faithful to the dense model than MosaicDiff.}
  Average distance of 1024 images generated with pruned FLUX 3 Image Klein models to the dense samples with the same prompt and noise, at 16 steps. Win rate is the share of prompts for which a method's sample is closer to the dense sample in AlexNet LPIPS than the other method's.}
  \begin{tabular}{@{}Fc|ccE@{}}
    \toprule
    Method & Removed & LPIPS$\downarrow$ & PSNR$\uparrow$ & Win rate$\uparrow$ \\
    \midrule
    MosaicDiff~\citep{Guo_2025_ICCV} & 29.9\% & 0.302 & 16.67 & 8.0\% \\
    \rowcolor{oursrow} \ours & 30.0\% & \textbf{0.203} & \textbf{18.89} & \textbf{92.0\%} \\
    \midrule
    MosaicDiff~\citep{Guo_2025_ICCV} & 40.1\% & 0.380 & 15.51 & 5.4\% \\
    \rowcolor{oursrow} \ours & 40.1\% & \textbf{0.261} & \textbf{17.64} & \textbf{94.6\%} \\
    \bottomrule
  \end{tabular}
\end{appendixtable}

\begin{figure}
  \centering
  \small
  \offinterlineskip
  \newcommand{\lowrow}[2]{\rotatebox{90}{\makebox[.108333\linewidth]{\scriptsize\sffamily #1}}\hspace{2pt}%
    \includegraphics[width=.975\linewidth]{media/flux-lowstep-#2.jpg}\par}%
  \lowrow{FLUX, 1 step}{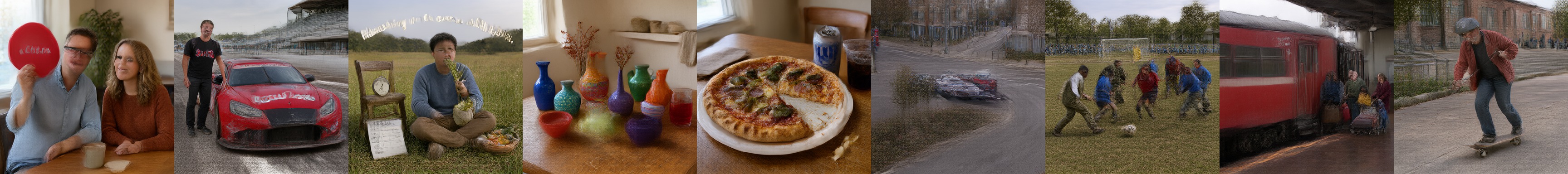}
  \lowrow{\ours, 1.36}{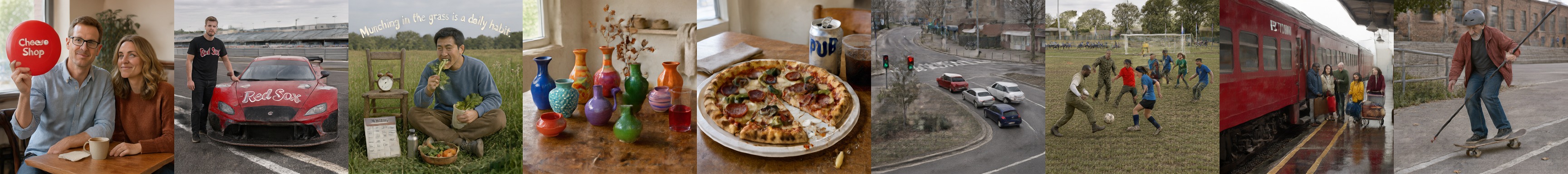}
  \lowrow{\ours, 1.50}{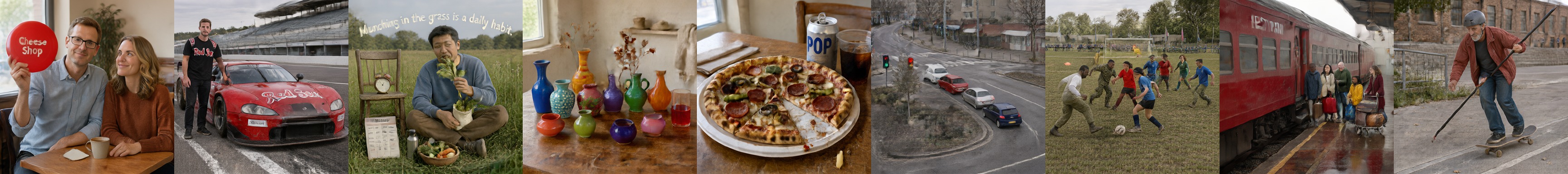}
  \lowrow{FLUX, 2 steps}{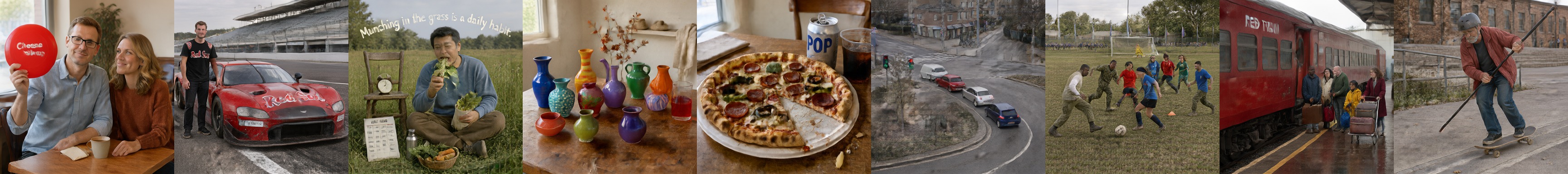}
  \lowrow{FLUX, 16 steps}{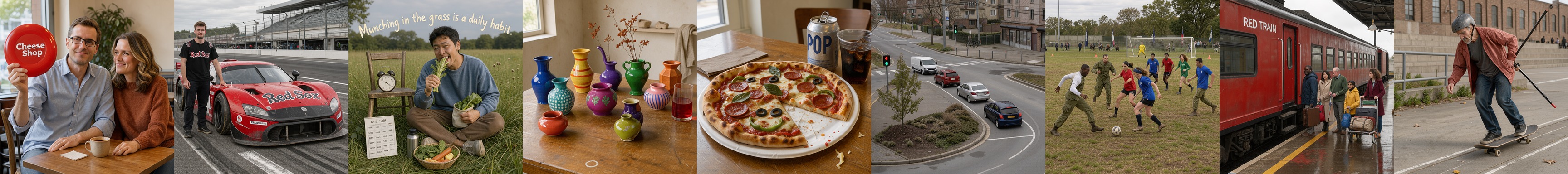}
  \caption{\textbf{\ours provides intermediate budgets between one and two dense steps, recovering structure and text.} FLUX 3 Image Klein samples of the dense model at one, two and 16 steps, and of \ours with the schedule adapter at two steps, with the first step pruned, costing 1.36 or 1.50 dense steps in total. Columns use the same prompt and initial noise.}
  \label{fig:supp:flux-lowstep}
\end{figure}

\noindent\textbf{Between one and two dense steps.} As shown in \cref{fig:supp:flux-iso}, the largest drop in ImageReward for the dense model occurs between two and one steps. We therefore investigate whether \ours can provide in-between budgets, using a pruned model for the first step and the dense one for the second, and report the results in \cref{tab:supp:flux-lowstep}. We find that, at a cost of 1.36 and 1.50 dense steps, \ours improves on a single dense step by 0.11 and 0.12 in ImageReward, matching two dense steps. Qualitatively, \ours recovers the structure and text readability lost with a single dense step, as shown in \cref{fig:supp:flux-lowstep}.

\begin{appendixtable}{.56}{6.5pt}{tab:supp:flux-lowstep}{%
  \textbf{On FLUX 3 Image Klein, \ours matches two dense steps at a lower cost.}
  ImageReward on 1024 COCO 2014 validation prompts for the dense model at one and two steps, and for \ours with the schedule adapter at two steps, pruning only the first step. Compute is the total cost in dense steps. Win rates are the share of prompts where \ours scores higher than each dense model, with the same prompt and noise.}
  \begin{tabular}{@{}Fcc|ccE@{}}
    \toprule
    & & & & \multicolumn{2}{c}{Win rate vs.} \\
    \cmidrule(l){5-6}
    Method & Steps & Compute & ImageReward$\uparrow$ & 1 step & 2 steps \\
    \midrule
    Dense & 1 & 1.00 & 1.064 & -- & -- \\
    \midrule
    \rowcolor{oursrow} \ours & 2 & 1.36 & 1.175 & 62.4\% & 46.9\% \\
    \rowcolor{oursrow} \ours & 2 & 1.50 & \textbf{1.183} & 65.4\% & 47.2\% \\
    \midrule
    Dense & 2 & 2.00 & 1.180 & -- & -- \\
    \bottomrule
  \end{tabular}
\end{appendixtable}

\FloatBarrier

\section{Experimental Details}
\label{sec:supp:details}

This section details the computation of per-unit costs, our training hyperparameters and the baselines.

\subsection{Cost Accounting}
\label{sec:supp:cost}

\noindent\textbf{Unit costs.}
In this paper we focus on the computational cost of prunable units, i.e., MLP neurons and attention heads. For the former, we consider the cost of the input and output projections, and for the latter we consider the costs of the query, key, value, and output projections, and of the self-attention operation. We measure costs in FLOPs, counting one FLOP for each multiplication and addition, equivalent to two FLOPs per MAC. With $N$ tokens of dimensionality $E$ and attention heads of dimensionality $d_h$, we measure the cost of an MLP neuron as $c_m = 4EN$, i.e., the cost of the input and output projections, or $c_m = 6EN$ for SwiGLU MLPs~\citep{shazeer2020glu}, taking into account the additional projection, and the cost of an attention head as $c_h = 8Ed_hN + (4d_h + 3)N^2$, where the first term accounts for the query, key, value and output projections, and the second accounts for the self-attention operation.

\noindent\textbf{Model cost.}
DiT-XL/2 and SiT-XL/2 share the same architecture, with $L = 28$ blocks, each containing $A = 16$ heads of size $d_h = 72$ and $H = 4608$ neurons, and $N = 256$ tokens of dimension $E = 1152$. The above formulas thus resolve to $c_m = 1179648$ FLOPs for an MLP neuron and $c_h = 188940288$ FLOPs for an attention head. Putting it all together, the prunable cost of the entire model is $L(Hc_m + Ac_h) = 236.8$ GFLOPs for a single forward pass. The non-prunable parts account for an additional 0.48 GFLOPs, i.e., $0.2\%$ of the dense cost.
FLUX 3 Image Klein has 28 joint, 5 image-only and 5 text-only blocks, each containing $A = 24$ heads of size $d_h = 128$ and $H = 9216$ SwiGLU neurons, with tokens of dimension $E = 3072$. We compute the cost of each unit with the number of tokens of its block, i.e., 1024 image tokens in image-only blocks, a nominal prompt of 320 tokens in text-only blocks, and 1344 tokens in joint blocks. The prunable cost of a forward pass is thus 11.6 TFLOPs, while the non-prunable parts account for an additional 42.2 GFLOPs, equivalent to $0.4\%$ of the dense cost.

\noindent\textbf{Trajectory cost.}
Under this accounting and classifier-free guidance, which requires the model to be run twice, the cost of a single image generation trajectory over 50 DDIM steps is 23.7 TFLOPs. When models are pruned to a constant budget, only the prunable cost is scaled, i.e., generating an image using a $40\%$ sparse model requires 14.3 TFLOPs. When a per-stage schedule is used, we instead consider the step-weighted mean of its stage costs. For this, we follow MosaicDiff and split the trajectory into three stages at $45\%$ and $90\%$ of the time interval, i.e., at timesteps 550 and 100 for DiT-XL/2. On a 50-step trajectory, this results in stages of 22, 23 and 5 steps, each of which has a cost $C_s$, for a total cost of $C = (22C_1 + 23C_2 + 5C_3) / 50$.

\subsection{Implementation Details}
\label{sec:supp:constants}

\noindent\textbf{Scoring.} We score units through guided rollouts of the 50-step sampler at $w = 1.8$.

\noindent\textbf{Adapter.} The adapter encodes the current time step and the budget using two 256-dimensional sinusoidal embeddings, and maps them to a code $h \in \mathbb{R}^{512}$ using a two-layer MLP with hidden size 512 and SiLU activations. The low-rank projections of \cref{eq:film} have rank $r = 16$.

\noindent\textbf{Training.} We train each adapter for 15000 steps with AdamW~\citep{adamw}, a batch size of 32, a learning rate of $10^{-3}$ with 200 warm-up steps and cosine decay to zero, gradient clipping at 1.0 and no weight decay. Each batch is composed of 16 dense trajectory states at $w = 1.8$, drawn from a bank of 2048 states, and 16 ImageNet latents noised at $t \sim \mathcal{U}\{0, \dots, 999\}$. We optimize the mean squared error of the four noise channels for both guidance branches.

\noindent\textbf{Weight magnitude.} Magnitude pruning removes the units with the smallest weights. In \cref{tab:pexp:ablations,tab:supp:noadapter}, we score each MLP neuron by the L2 norm of its weights in the input and output projections, and each head by the L2 norm of its weights in the QKV and output projections. As norms are not comparable across blocks and unit types, we remove the same share of neurons and heads from every block.

\begin{samepage}
\noindent\textbf{Diff-Pruning~\citep{fang2023structural}.} Diff-Pruning is a structured pruning method for diffusion models, which scores units by a first-order Taylor expansion of the denoising loss. Following the official implementation, we accumulate gradients on 128 ImageNet training latents, starting from the lowest noise level and stopping once the loss falls below $5\%$ of its maximum.\par
\end{samepage}

\noindent\textbf{Wanda~\citep{sun2024simple}.} Wanda is a pruning method for large language models, which scores each weight by its magnitude, scaled by the norm of its input activation. We score each unit by summing the scores of its weights in the output projection, i.e., one column for an MLP neuron and $d_h$ columns for an attention head. We collect activations on the dense sampling trajectories of 256 images at $w = 1.8$.

\subsection{Baselines}
\label{sec:supp:baselines}

We compare our method against two stage-wise pruning methods, MosaicDiff and Diff-ES, and a router-based architecture, DyDiT.

\noindent\textbf{MosaicDiff~\citep{Guo_2025_ICCV}.} MosaicDiff is a structured pruning method for DiTs, which splits the sampling trajectory into the three stages described in \cref{sec:supp:cost}. Each stage uses a separately pruned and weight-corrected model, calibrated on 1024 images. We report performance at $27.9\%$ and $40.6\%$ trajectory sparsity, using the official per-stage sparsities, i.e., $(60\%, 4\%, 10\%)$ and $(80\%, 8\%, 30\%)$. Under our accounting, these remove $(58.6\%, 2.6\%, 8.6\%)$ and $(78.2\%, 7.4\%, 28.2\%)$ of the prunable compute of each stage.

\noindent\textbf{Diff-ES~\citep{diff-es}.} Diff-ES is a structured pruning method for DiTs, which splits the sampling trajectory into 10 stages and searches the sparsity of each stage with an evolutionary algorithm. Each stage uses pruned and weight-corrected projection layers, precomputed for every sparsity level on 1024 calibration images. We report performance at $28.8\%$ and $38.1\%$ trajectory sparsity, using schedules searched with the official implementation.

\noindent\textbf{DyDiT~\citep{zhao2024dydit}.} DyDiT fine-tunes a DiT-XL/2 alongside a router that picks which attention heads, MLP neurons and tokens to use for each forward pass, conditioned on the sample and time step, aiming to achieve a given target compute ratio on average. We report numbers for $29.6\%$, $29.0\%$ and $32.4\%$ average trajectory sparsity at 50, 20 and 10 steps, respectively, using the official checkpoint with $\lambda = 0.7$.
\FloatBarrier

\end{document}